\documentclass[letterpaper]{article}
\usepackage{aaai2027}
\usepackage[hyphens]{url}
\usepackage{graphicx}
\usepackage{natbib}
\usepackage{caption}
\usepackage{amsmath}
\usepackage{amssymb}
\usepackage{booktabs}
\usepackage{algorithm}
\usepackage{algorithmic}
\usepackage{eso-pic}
\usepackage{multirow}
\usepackage{pifont}
\newcommand{\cmark}{\ding{51}}
\newcommand{\xmark}{\ding{55}}
\newcommand{\Description}[1]{}
\title{SLA: Sample- and Layer-Adaptive Acceleration for Multimodal In-Context Learning Models}
\author{Wenbo Li\equalcontrib, Ji Ma\equalcontrib, Wei Suo\corresponding, Peng Wang}
\affiliations{
School of Computer Science, Northwestern Polytechnical University\\
Xi'an 710129, China\\
\{liwenbo00, maji\}@mail.nwpu.edu.cn, \{suowei, peng.wang\}@nwpu.edu.cn
}

\begin{document}

\AddToShipoutPictureFG*{%
  \AtPageUpperLeft{%
    \put(0,-55){\makebox[\paperwidth][c]{\normalfont\small\bfseries Accepted at AAAI 2027}}%
  }%
}
\maketitle

\begin{abstract}
Multimodal in-context learning (M-ICL) enables large vision-language models (LVLMs) to adapt to downstream tasks via a few demonstrations, but its high computational cost limits practical deployment in resource-constrained scenarios.  Existing acceleration methods largely focus on pruning redundant visual tokens and typically apply uniform compression
policies for all user queries. In this paper, we first conduct extensive empirical analyses and show that M-ICL redundancy is highly query- and model-dependent. At the sample level, many simple queries can be answered in the zero-shot setting, and model uncertainty serves as an effective proxy for sample difficulty. At the model level, the importance of visual tokens varies significantly across layers, with intermediate layers exhibiting higher redundancy. Building on these insights, we propose Sample- and Layer-adaptive Acceleration (SLA), a training-free framework that adaptively determines whether to enable M-ICL for each query and how to prune visual tokens across layers.
Specifically, SLA combines sample-level uncertainty-guided routing with layer-level dynamic token pruning, thereby reducing unnecessary computation while preserving multimodal reasoning performance. Extensive experiments on eight benchmarks with four LVLMs show that SLA improves model-level average relative performance by 3.4\%. On OpenFlamingo-9B, SLA respectively reduces average Attention-FLOPs and latency by 59.2\% and 55.3\%.

\end{abstract}
\begin{links}
\link{Code}{https://github.com/DOUSHABAOLIDHONGDOU/SLA}
\end{links}

\begin{sloppypar}

\begin{figure}
    \centering
    \Description{Comparison of different M-ICL acceleration methods showing pruning vs adaptive strategy.}
    \includegraphics[width=1\linewidth]{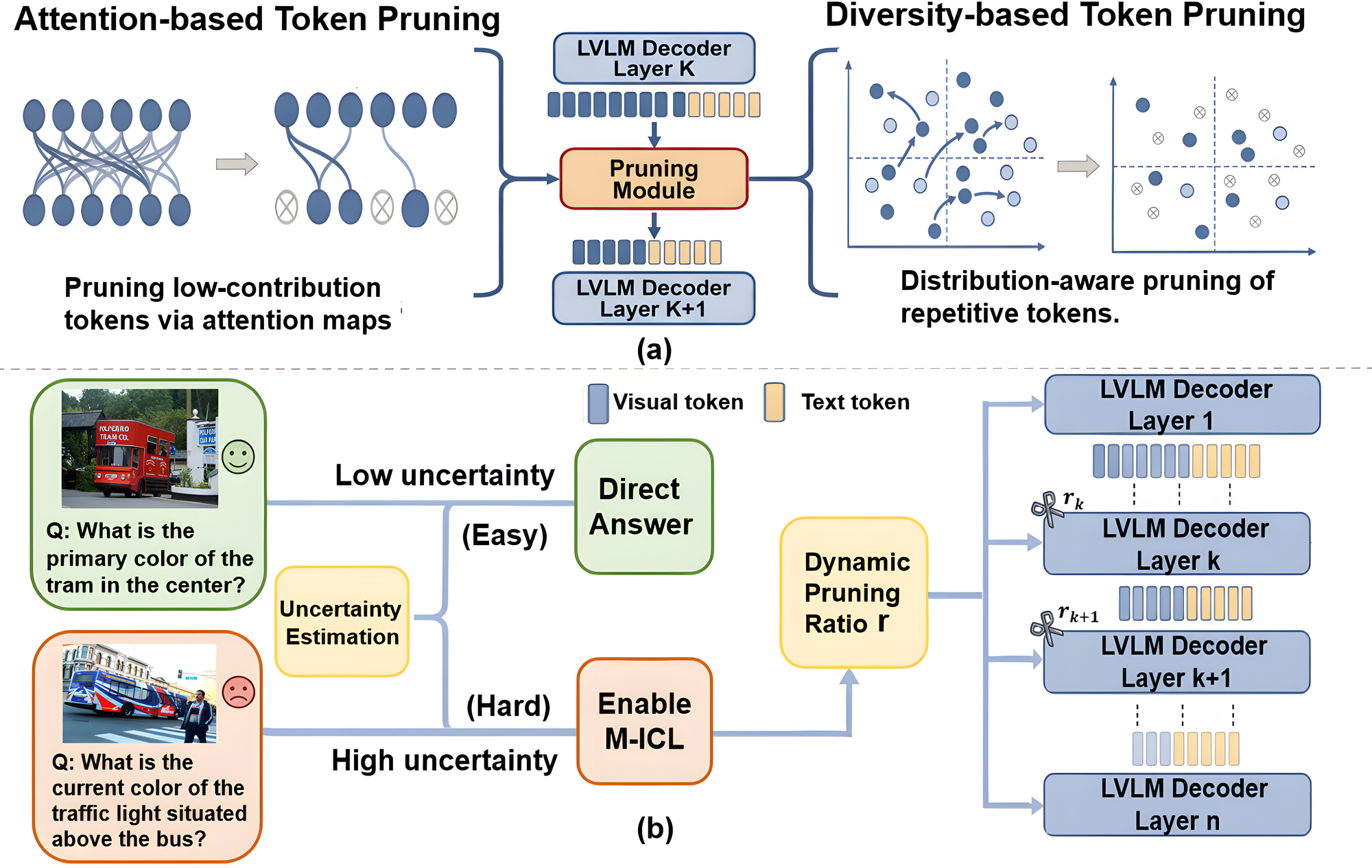}
    \caption{Comparison of different M-ICL acceleration methods. (a) Prior visual token pruning approaches use attention-based ranking or diversity-based clustering to discard redundant tokens.
    (b) Our SLA introduces a sample- and layer-adaptive framework to dynamically adjust the acceleration strategy for different user queries and model layers.}
    \label{fig:1}
\end{figure}

\section{Introduction}
In-context learning (ICL) has emerged as a powerful paradigm that enables Large Language Models (LLMs) to solve new tasks by leveraging a few In-Context Demonstrations (ICDs)~\cite{ICL_survey1,ICL_survey2}. Building on this success, Multimodal In-Context Learning (M-ICL) extends this technique to Large Vision-Language Models (LVLMs) by using image–text pairs as context, enabling flexible adaptation to downstream multimodal tasks, such as visual question answering~\cite{M_ICL_survey4,M_ICL_survey5,M_ICL_survey6} and complex multimodal reasoning ~\cite{IDEFICS,M_ICL_survey2,M_ICL_survey3}.
Although M-ICL models have made notable progress, they still suffer from substantial computational overhead~\cite{gao2025aim}.
For example, 32-shot inference with OpenFlamingo-9B ~\cite{openflamingo} incurs approximately \textbf{25.1$\times$} higher computational overhead than zero-shot inference, limiting the applicability in resource-constrained scenarios.

To accelerate inference, recent studies have explored pruning redundant visual tokens using attention ranking~\cite{attention_based_prune1, fastv} or diversity clustering~\cite{Divprune_diversity,visual_pruning_studies1}. As illustrated in Fig.~\ref{fig:1}(a), attention-based methods prune low-contribution tokens identified by attention maps, whereas diversity-based methods retain representative tokens and discard repetitive ones in the visual feature space.  While these methods can effectively preserve the reasoning capability of M-ICL models and improve inference efficiency, they typically employ \textbf{pre-defined} pruning ratios for all user queries, leading to two major limitations:
(1) From the input perspective, a fixed pruning ratio fails to capture differences in sample difficulty, whereas an ideal scheme should preserve more computation for hard samples and apply more aggressive acceleration to easy ones.
(2) From the model perspective, recent studies have revealed that LVLMs process visual information differently across layers~\cite{layer_redundancy,visual_process_1,visual_process_2}.
Since M-ICL builds upon LVLMs, it remains unclear whether a pre-defined pruning scheme should be applied to all layers without considering layer-wise differences.

In this paper, we first conduct exploratory experiments to further analyze the aforementioned limitations and derive the following insights (see Sec.~\ref{sec:analysis} for detailed discussions).
(1) \textbf{Sample-level:} We experimentally demonstrate that a substantial portion of simple questions can be answered in the \textit{zero-shot} setting, suggesting considerable room for reducing inference overhead. Moreover, we find that M-ICL models' internal uncertainty serves as an effective proxy for sample difficulty, enabling us to distinguish between easy and hard user queries in a principled manner.
(2) \textbf{Layer-level:} We observe that the contribution of visual tokens is highly layer-dependent. Attention visualizations show that shallow and deep layers attend more to visual tokens and therefore should avoid aggressive pruning, whereas intermediate layers exhibit greater visual token redundancy and are more suitable for adaptive token pruning.

Building on these insights, we propose a training-free framework called \textbf{S}ample- and \textbf{L}ayer-adaptive \textbf{A}cceleration (\textbf{SLA}) for M-ICL models,  which dynamically determines \textbf{whether} to enable M-ICL for each sample and \textbf{how} to prune tokens at each layer.
As shown in Fig.~\ref{fig:1}(b), SLA uses the model’s internal uncertainty to identify samples that can be answered without context demonstrations, and performs layer-aware visual token pruning when M-ICL is enabled. Specifically, we first design an uncertainty-guided routing module that leverages the predictive uncertainty under the zero-shot setting to determine whether additional in-context demonstrations are necessary. Moreover, as the redundancy of visual tokens differs across layers, we further propose a dynamic token pruning module that adaptively determines the pruning ratio for each layer according to the semantic similarity between the query and the image.
Benefiting from the above designs, SLA not only reduces the computational costs of M-ICL models by a large margin, but also effectively preserves their general perception and reasoning capabilities. More importantly, our method is training-free and highly compatible with different context selection strategies (\textit{e.g.,} cosine similarity~\cite{semantic_similarity} and RICES~\cite{openflamingo}), demonstrating strong potential for practical deployment in diverse M-ICL scenarios.

In summary, we make the following contributions:

\begin{list}{$\bullet$}{
\setlength{\leftmargin}{1.05em}
\setlength{\labelwidth}{0.7em}
\setlength{\labelsep}{0.35em}
\setlength{\itemindent}{0pt}
\setlength{\itemsep}{0pt}
\setlength{\parsep}{0pt}
\setlength{\topsep}{0pt}
\setlength{\partopsep}{0pt}
}
\item We analyze the limitations of existing M-ICL acceleration methods from both the sample and layer perspectives. Our results show that many simple queries can be handled in a zero-shot manner, while the importance of visual tokens varies across layers.
\item We propose \textbf{S}ample- and \textbf{L}ayer-adaptive \textbf{A}cceleration (\textbf{SLA}), a training-free framework for M-ICL models that dynamically determines whether to invoke M-ICL for each query and how to prune visual tokens at the layer level when M-ICL is enabled.
    \item Extensive experiments on eight multimodal benchmarks with four LVLMs show that SLA improves model-level average relative performance by \textbf{3.4\%}. On OpenFlamingo-9B, SLA respectively reduces average Attention-FLOPs and latency by \textbf{59.2\%} and \textbf{55.3\%}.
\end{list}
\section{Related Work}
\subsection{Multimodal In-Context Learning}

Large Vision-Language Models (LVLMs), including OpenFlamingo~\cite{openflamingo}, IDEFICS~\cite{IDEFICS}, Qwen-VL~\cite{qwen3}, and LLaVA~\cite{li2024llava}, jointly process visual tokens and text for multimodal reasoning~\cite{multimodal_survey1,multimodal_survey2,multimodal_survey3}. Multimodal in-context learning (M-ICL) conditions LVLMs on interleaved image--text demonstrations, whose utility can be improved through demonstration-selection strategies, including similarity-based retrieval and diversity-aware selection~\cite{ICL_survey1,ICL_survey2,M_ICL_survey3,diversity-oriented-selectionl,semantic_similarity}. However, additional demonstrations lengthen the visual sequence and substantially increase attention computation~\cite{fastv,sparsevlm,Divprune_diversity}, motivating efficient inference that preserves M-ICL benefits while reducing redundant visual computation.

\subsection{Efficient Multimodal In-Context Inference}

Existing acceleration methods include visual-token reduction, cache optimization, and fine-tuning. FastV~\cite{fastv}, FitPrune~\cite{fit_prune}, and related methods use attention, sparsity, or diversity for pruning~\cite{Hired_attention_based,sparsevlm,Divprune_diversity}. CATP~\cite{catp} is the closest training-free acceleration method specifically designed for M-ICL, using progressive visual-token pruning within the demonstration-conditioned context. Unlike CATP, SLA jointly decides whether M-ICL should be invoked for each query and how to allocate the final Slow-path visual-token budget across layers. KV-cache methods instead compress cached states~\cite{kvcache1,kvcache2,kvcache3}, while M3~\cite{M3} and withdrawal-based approaches~\cite{vtw} require additional training.
\section{Exploring Redundancy in Multimodal In-Context Learning}
\label{sec:analysis}

\subsection{Preliminary}

Unlike traditional LVLMs, M-ICL models prepend a set of demonstration samples to the query, enabling flexible downstream task adaptations. In particular, given a demonstration pool $\mathcal{S}$, the input sequence is constructed as
\begin{equation}
\mathcal{D} = \{(\mathbf{I}_1, Q_1, \mathbf{y}_1), \ldots, (\mathbf{I}_N, Q_N, \mathbf{y}_N), (\hat{\mathbf{I}}, \hat{Q})\},
  \label{eq:icl_sequence}
\end{equation}
where $\mathcal{S} = \{(\mathbf{I}_i, Q_i, \mathbf{y}_i)\}_{i=1}^{|\mathcal{S}|}$, and $\mathbf{I}_i$, $Q_i$, and $\mathbf{y}_i$ denote the image, question, and answer of the $i$-th sample, respectively. The first $N$ triplets are in-context demonstrations, and $\hat{Q}$ is the user query.
Each image $\mathbf{I}_i$ is encoded into visual tokens by a Perceiver Resampler~\cite{openflamingo,M_ICL_survey2}, which interacts with text tokens through the cross-attention mechanism~\cite{vaswani2017attention}.

While effective, this M-ICL paradigm introduces substantial computational overhead due to the long context sequence. Recent studies improve efficiency through visual-token pruning~\cite{fastv,Divprune_diversity,sparsevlm}, but they mainly optimize computation after the multimodal demonstration context has already been constructed. In this section, we examine two complementary questions that are not jointly addressed by existing approaches: (1) whether every user query benefits from enabling in-context demonstrations, and (2) how visual-token redundancy evolves across layers once M-ICL is invoked.

\begin{figure}[t]
    \centering
    \includegraphics[width=1\linewidth]{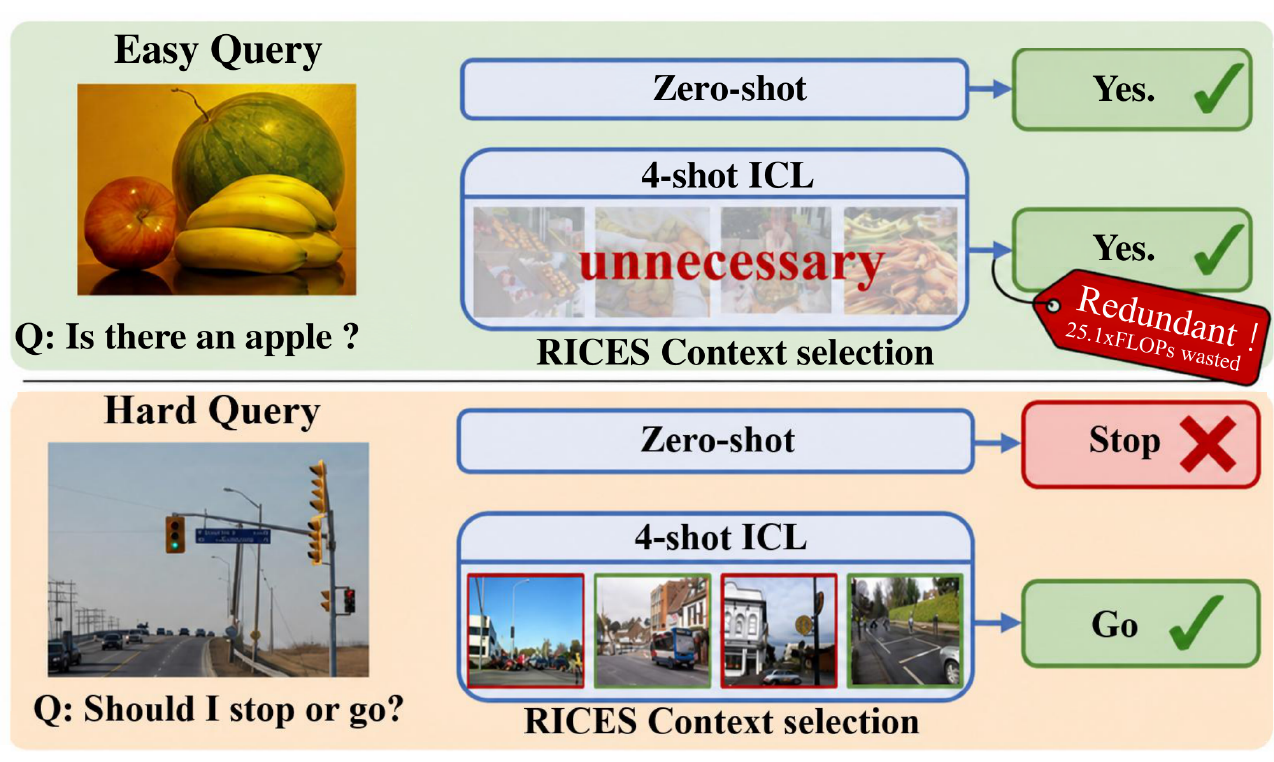}
    \caption{Qualitative analysis of easy and hard user queries. For easy queries, M-ICL models can produce correct answers with zero-shot inference, while hard queries require in-context examples to yield accurate responses.}
    \label{fig:placeholder1a}
\end{figure}

\subsection{Finding 1: M-ICL Is Unnecessary for Simple Queries}
\label{sec:analysis_context}

Intuitively, humans tend to answer simple questions quickly, while complex ones often require external hints or additional context~\cite{human_think_fast_slow1,human_think_fast_slow2,human_think_fast_slow3}. In this section, we extend this intuition to M-ICL models and investigate whether all queries indeed require in-context demonstrations. As shown in Fig.~\ref{fig:placeholder1a}, we conduct a qualitative analysis using OpenFlamingo-9B~\cite{openflamingo}. For easy queries, such as identifying the largest fruit in an image, the model already produces the correct answer under zero-shot inference. In contrast, for more challenging queries that require contextual guidance, zero-shot inference may fail, while M-ICL can effectively correct the prediction.

\begin{figure}
    \centering
    \includegraphics[width=\linewidth,height=0.60\linewidth]{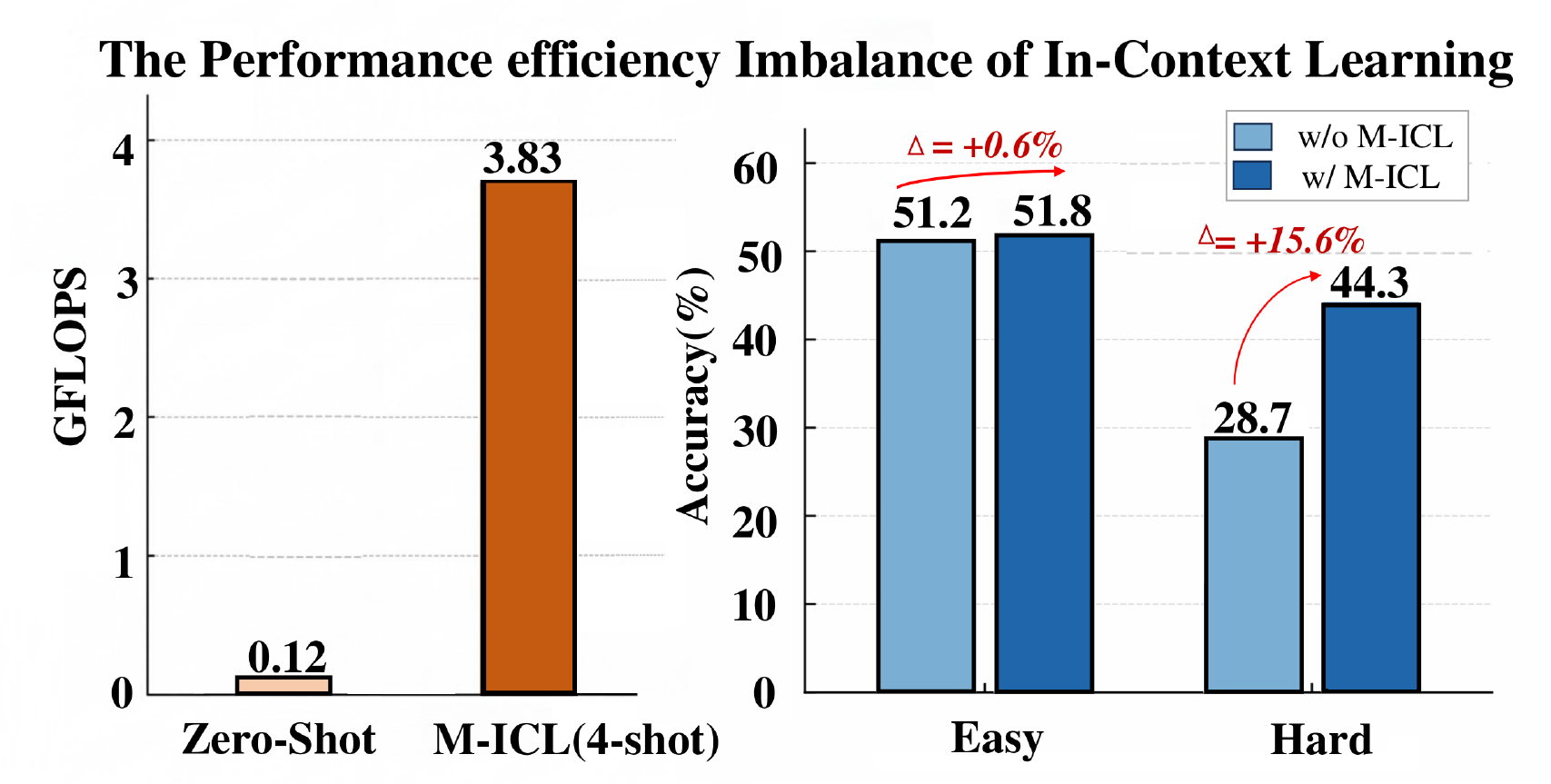}
    \caption{Comparison of zero-shot and 4-shot M-ICL on VQAv2. Left: per-sample computational cost. Right: accuracy on easy and hard queries.}
    \label{fig:placeholder1b}
\end{figure}

To quantitatively validate the above observations, we first sample 5,000 data instances from VQAv2~\cite{vqa2v}, OK-VQA~\cite{okvqa}, TextVQA~\cite{textvqa}, and COCO Captions~\cite{coco}. Then, these samples are divided into \textbf{easy} and \textbf{hard} splits by three graduate-level annotators. In general, easy queries mainly involve direct visual recognition, while hard queries require more complex reasoning. For data quality, the annotators achieve a high inter-annotator agreement with mean pairwise Cohen's $\kappa$ = 0.8, indicating the reliability of the human annotations~\cite{Cohen}.
After obtaining the labels, we compare zero-shot inference with 4-shot M-ICL and report the results in Fig.~\ref{fig:placeholder1b}. From the figure, it can be observed that the results reveal a clear performance-efficiency imbalance. On the one hand, M-ICL incurs substantially higher computational overhead, increasing the per-sample FLOPs from 0.12 to 3.83. On the other hand, the performance gains of M-ICL vary significantly across sample difficulty. In particular, for easy queries, zero-shot inference already achieves strong performance, improving only marginally from 51.2\% to 51.8\% (\textit{i.e.,} +0.6\%) with M-ICL. In contrast, for hard queries, M-ICL yields obvious performance improvements, boosting accuracy from 28.7\% to 44.3\% (\textit{i.e.,} +15.6\%).

Based on the above experiments, we conclude that the usefulness of in-context demonstrations is highly query-dependent: for easy queries, they bring limited performance gains despite substantial computational cost; for hard queries, the performance improvements become more pronounced. These observations suggest that \textbf{\textit{a substantial portion of simple queries can be handled in the zero-shot setting, showing considerable room for reducing the inference overhead of standard M-ICL.}}

\subsection{Finding 2: Model Uncertainty Indicates Sample Difficulty}
\label{sec:analysis_context2}

The above analyses show that M-ICL is unnecessary for simple queries. However, the sample difficulty labels used in the analyses rely on human annotation, which is unavailable in practical deployments.
Inspired by prior works on uncertainty estimation~\cite{chen2024context,zou2025look}, we investigate whether the model's internal uncertainty captures sample difficulty and can therefore serve as an effective signal to determine the necessity of external demonstrations.

To quantitatively verify this hypothesis, we perform zero-shot inference on 5,000 samples from four datasets: VQAv2~\cite{vqa2v}, TextVQA~\cite{textvqa}, OK-VQA~\cite{okvqa}, and COCO Captions~\cite{coco}. Here, OpenFlamingo~\cite{openflamingo} is used as the backbone LVLM. Given an input image $\hat{\mathbf{I}}$ and a question $\hat{Q}$, the M-ICL model generates a response autoregressively conditioned on the input context. At each decoding step $t$, the model outputs a probability distribution $\mathbf{p}_t \in \mathbb{R}^{|\mathcal{V}|}$ over the vocabulary $\mathcal{V}$. We define the predictive uncertainty at step $t$ as the normalized entropy:
\begin{equation}
e_t = \frac{-\sum_{v=1}^{|\mathcal{V}|} p_t(v) \log p_t(v)}{\log |\mathcal{V}|}.
\label{eq:uncertainty_count}
\end{equation}
To obtain an overall uncertainty score for each input sample, we calculate the sample-level uncertainty $U(\hat{Q})$ by averaging $e_t$ over all decoding steps.

\begin{figure}[t]
    \centering
    \includegraphics[width=\linewidth,keepaspectratio]{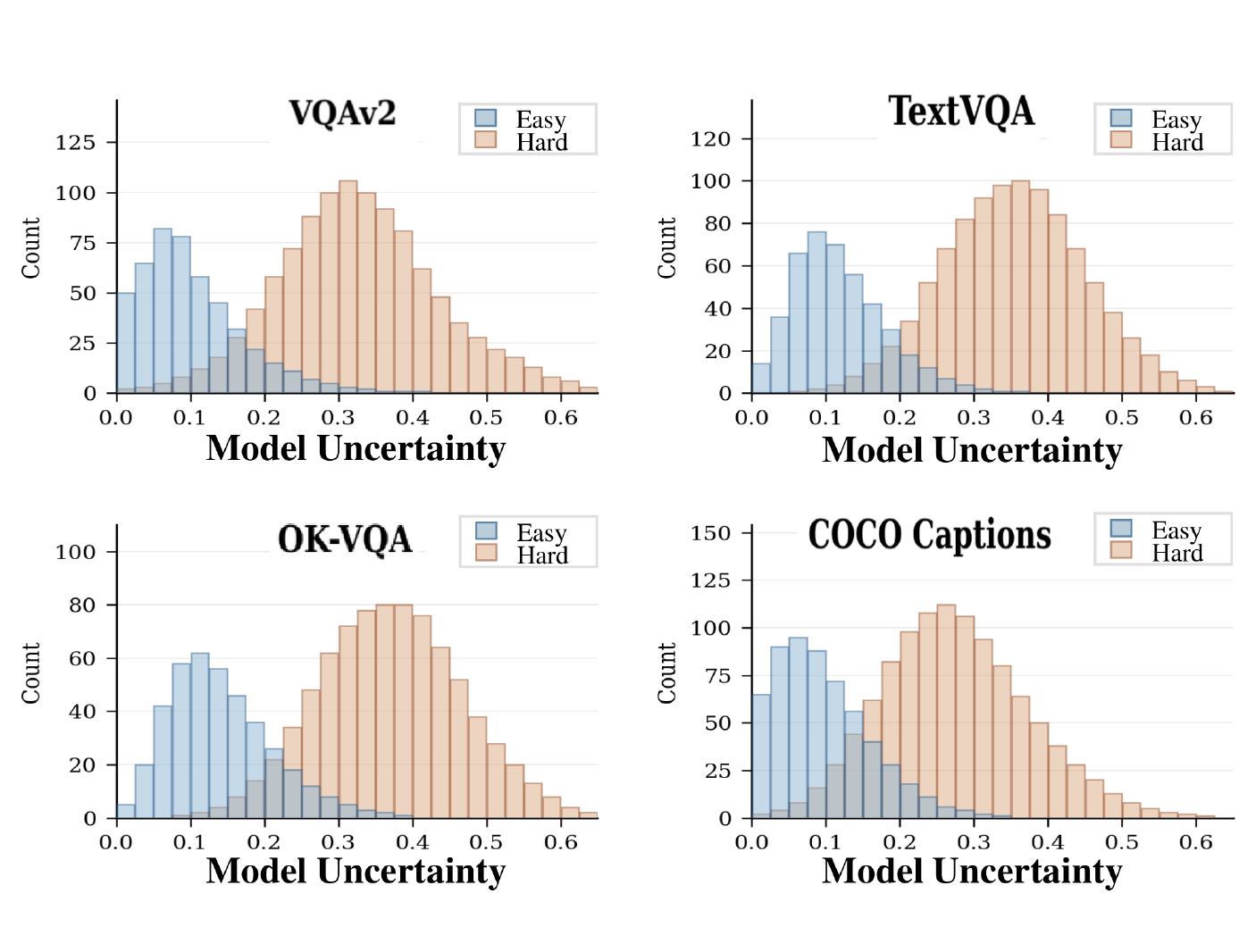}
    
    \caption{Model uncertainty for easy and hard samples across four benchmarks. Easy samples consistently show lower uncertainty than hard samples.}
    \label{fig:placeholder2}
\end{figure}

Figure~\ref{fig:placeholder2} shows lower uncertainty for human-annotated easy samples than for hard samples across all four datasets. Predictive entropy further predicts positive sample-level ICL gain, achieving a macro-average AUROC/AUPRC of \textbf{0.720}/\textbf{0.400}. Moreover, confidence-signal and operating-point comparisons are provided in Supplementary Sec.~B.1, with failure cases in Sec.~B.2. \textbf{\textit{To conclude, these results show that model uncertainty is positively associated with sample difficulty and can serve as an effective signal for determining whether in-context demonstrations are needed.}}

\begin{figure}[t]
    \centering
    \includegraphics[width=1\linewidth]{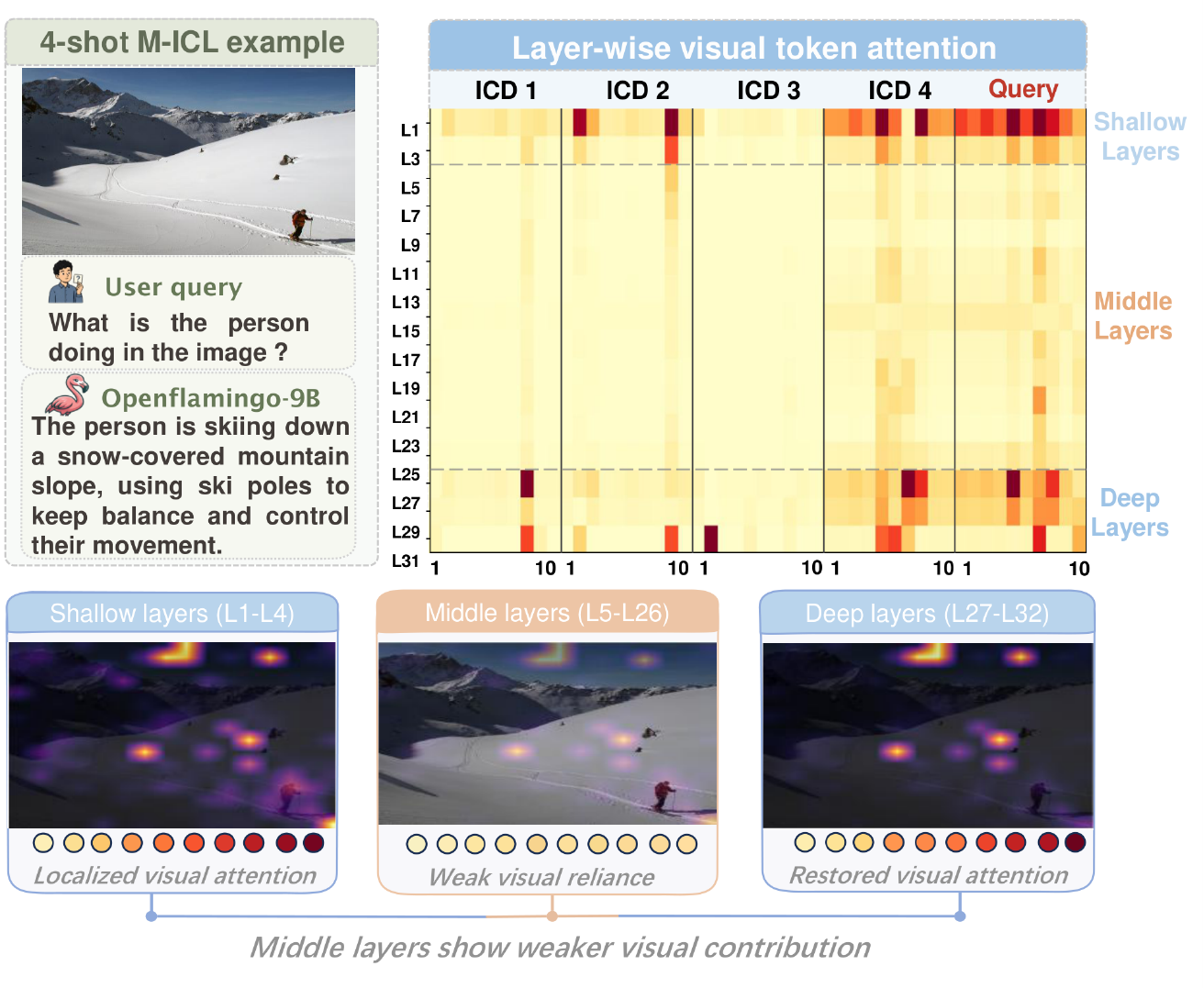}
    
\caption{Layer-wise visual attention in M-ICL models. The qualitative example shows how attention is distributed across layers. Quantitative gated-residual contribution and matched-budget pruning analyses are provided in Supplementary Sec.~C.4.}
    \label{fig:placeholder3}
\end{figure}

\subsection{Finding 3: Visual Redundancy Varies Across Layers}
\label{sec:analysis_token}

The necessity of demonstrations is sample-dependent, but enabling M-ICL introduces many visual tokens. Methods use fixed pruning schedules after the context is enabled~\cite{fastv,Divprune_diversity,sparsevlm}. We ask how visual dependence evolves across layers in M-ICL with interleaved demonstration images: \textit{does the contribution of visual tokens remain uniform across layers?}

To answer this question, we analyze the layer-wise attention distributions between question tokens and visual tokens. The experiments are conducted using OpenFlamingo-9B under the 4-shot setting, with ICDs selected via the RICES strategy~\cite{openflamingo}. The analysis is performed on 5,000 samples from VQAv2. Specifically, we use cross-attention scores from question tokens to visual tokens as a proxy and aggregate them across all attention heads to measure the overall contribution of visual information. We find that shallow layers account for nearly $80\%$ of the visual contribution, while middle layers contribute less than $20\%$. This non-uniform pattern indicates that shallow layers dominate visual grounding, whereas matched-budget pruning produces a larger average drop in deep than in middle layers, suggesting greater sensitivity near final prediction.

Moreover, we conduct qualitative analyses to provide an intuitive understanding of this observation. As shown in Fig.~\ref{fig:placeholder3}, shallow layers establish visual grounding, middle layers exhibit reduced visual reliance, and deep layers aggregate the retained visual evidence to support stable output generation.
Overall, \textbf{\textit{these findings suggest that visual redundancy in M-ICL models is highly layer-dependent.
Therefore, applying a pre-defined pruning ratio across all layers is suboptimal.}}

\section{Sample- and Layer-adaptive Acceleration Framework}
  \label{sec:method}

\begin{figure}[t]
    \centering
    \includegraphics[width=\columnwidth,draft=false,keepaspectratio]{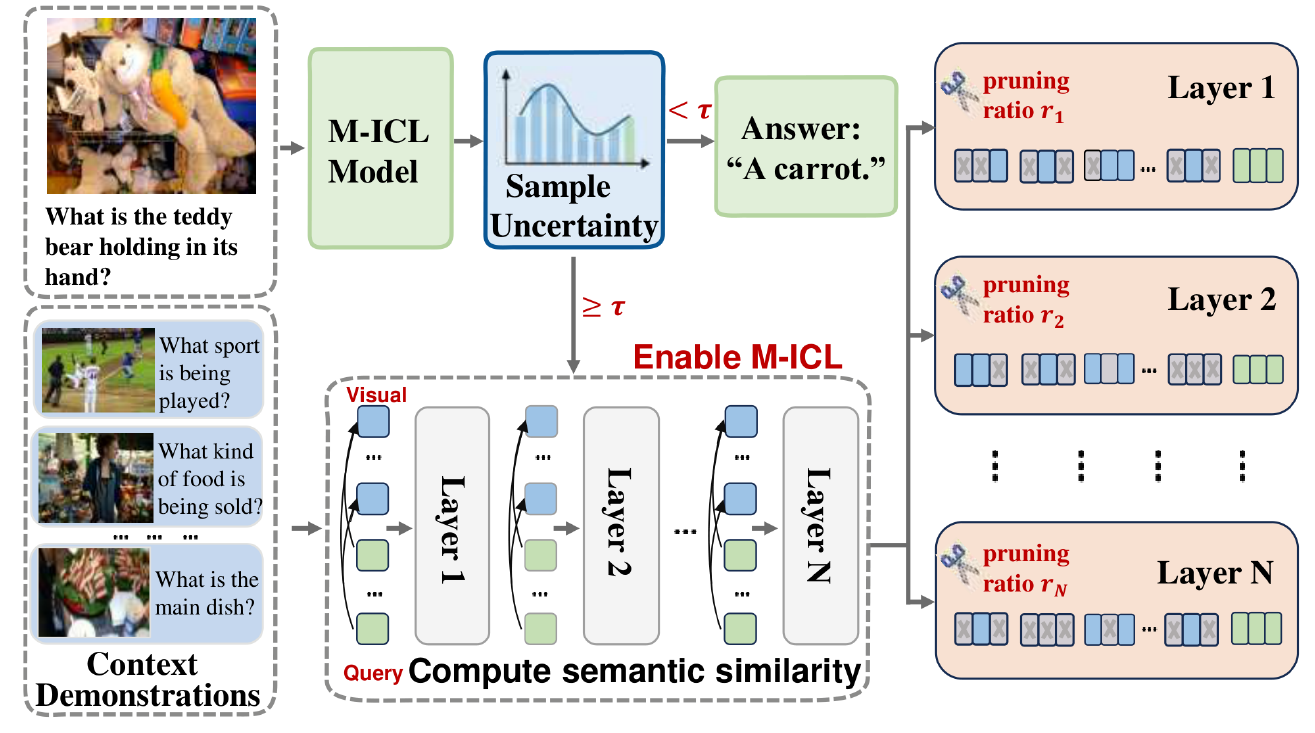}
    \caption{Overview of SLA, which combines uncertainty-guided routing with layer-adaptive visual token pruning for efficient M-ICL inference.}
    \label{fig:framework}
\end{figure}

Sec.~\ref{sec:analysis} shows that (1) model uncertainty reflects sample difficulty, and simple queries can be answered zero-shot; (2) visual contributions vary across layers, with greater redundancy in middle layers. Building on these insights, we propose \textbf{S}ample- and \textbf{L}ayer-adaptive \textbf{A}cceleration (\textbf{SLA}) for multimodal in-context learning models.
As illustrated in Fig.~\ref{fig:framework}, SLA is a training-free framework that dynamically adjusts inference at both the sample and layer levels. At the sample level, the \textit{Uncertainty-Guided Routing} module in Sec.~\ref{sec:routing} assesses query uncertainty and directs simple queries to the zero-shot path without context demonstrations. For complex queries routed to M-ICL, the \textit{Dynamic Token Pruning} module in Sec.~\ref{sec:pruning module} adapts pruning across layers.

\subsection{Uncertainty-Guided Routing Module}
\label{sec:routing}

Given the query image $\hat{\mathbf{I}}$ and question $\hat{Q}$, we first perform a lightweight zero-shot inference and estimate internal uncertainty. Specifically, we quantify predictive uncertainty using normalized entropy (\textit{i.e.,} Eq.~\eqref{eq:uncertainty_count}) and average the resulting scores for each input sample. Since the uncertainty of M-ICL models correlates with sample difficulty, a higher uncertainty value indicates that the query is more challenging and may require additional in-context demonstrations, whereas a lower value reflects higher model confidence. Each query is then routed to one of two computational paths:
  \begin{equation}
      \text{Path}(\hat{Q}) =
      \begin{cases}
          \textsc{Fast} & \text{if } U(\hat{Q}) < \tau, \\
          \textsc{Slow} & \text{if } U(\hat{Q}) \geq \tau.
      \end{cases}
      \label{eq:routing}
  \end{equation}
Here, $\tau$ denotes a predefined uncertainty threshold. For queries assigned to the \textsc{Fast} path, the zero-shot prediction is returned directly, thereby bypassing the costly ICD retrieval process and accelerating inference. In contrast, for queries assigned to the \textsc{Slow} path, $N$ demonstration triples ${(I_k, Q_k, y_k)}_{k=1}^N$ are retrieved and prepended to the query to enable multimodal in-context learning.

\begin{table*}[t]
\centering
\scriptsize
\setlength{\tabcolsep}{1.8pt}
\renewcommand{\arraystretch}{0.88}
\begin{tabular*}{\textwidth}{@{\extracolsep{\fill}}l*{6}{c}@{\hspace{4pt}\vrule width 0.4pt\hspace{4pt}}*{7}{c}@{}}
\hline
\multicolumn{7}{c@{\hspace{4pt}\vrule width 0.4pt\hspace{4pt}}}{\textbf{OpenFlamingo-9B}~\cite{openflamingo}} &
\multicolumn{7}{c}{\textbf{LLaVA-NeXT-8B}~\cite{li2024llava}} \\
\hline
\textbf{Method} & \textbf{VQAv2} & \textbf{OK-VQA} & \textbf{COCO} & \textbf{TextVQA} & \textbf{VizWiz} & \textbf{Avg.Rel. (\%)} &
\textbf{OK-VQA} & \textbf{TextVQA} & \textbf{VizWiz} & \textbf{GQA} & \textbf{MMStar} & \textbf{MME-RW} & \textbf{Avg.Rel. (\%)} \\
\hline
Vanilla & 53.52 & 39.62 & 99.82 & 28.22 & 34.23 & 100.00 & 68.13 & 71.98 & 39.23 & 67.06 & 39.47 & 38.61 & 100.00 \\
FastV~{\scriptsize\textcolor{gray}{[ECCV'24]}} & 52.90 & 39.10 & 102.10 & 27.10 & 35.83 & 100.10 & 65.89 & 69.10 & 35.09 & 64.79 & 37.47 & 39.24 & 95.89 \\
FitPrune~{\scriptsize\textcolor{gray}{[AAAI'25]}} & 51.80 & 38.20 & 99.06 & 26.30 & 35.81 & 98.05 & 65.00 & 66.75 & 33.70 & 62.30 & 37.27 & 38.72 & 93.61 \\
SparseVLM~{\scriptsize\textcolor{gray}{[ICML'25]}} & 49.80 & 36.90 & 97.20 & 24.80 & 35.77 & 95.19 & 60.11 & 57.44 & 28.15 & 56.04 & 35.73 & 37.99 & 85.38 \\
HiRED~{\scriptsize\textcolor{gray}{[AAAI'25]}} & 48.90 & 36.10 & 96.50 & 24.20 & 35.54 & 93.75 & 67.24 & 70.86 & 37.58 & 65.86 & 39.00 & 38.72 & 98.37 \\
DivPrune~{\scriptsize\textcolor{gray}{[CVPR'25]}} & 46.50 & 34.50 & 94.80 & 22.80 & 36.07 & 91.02 & 67.56 & 69.19 & 38.22 & 65.64 & 39.47 & 39.08 & 98.64 \\
\textbf{SLA~(ours)} & \textbf{54.41} & \textbf{41.50} & \textbf{103.80} & \textbf{31.50} & \textbf{37.13} & \textbf{106.10} & \textbf{69.51} & \textbf{72.75} & \textbf{39.72} & \textbf{68.29} & \textbf{40.53} & \textbf{39.86} & \textbf{102.02} \\
\hline
\multicolumn{7}{c@{\hspace{4pt}\vrule width 0.4pt\hspace{4pt}}}{\textbf{IDEFICS-9B}~\cite{IDEFICS}} &
\multicolumn{7}{c}{\textbf{Qwen3-VL-8B-Instruct}~\cite{qwen3}} \\
\hline
\textbf{Method} & \textbf{VQAv2} & \textbf{OK-VQA} & \textbf{COCO} & \textbf{TextVQA} & \textbf{VizWiz} & \textbf{Avg.Rel. (\%)} &
\textbf{OK-VQA} & \textbf{TextVQA} & \textbf{VizWiz} & \textbf{GQA} & \textbf{MMStar} & \textbf{MME-RW} & \textbf{Avg.Rel. (\%)} \\
\hline
Vanilla & 54.90 & 49.24 & 96.45 & 27.63 & 34.97 & 100.00 & 71.20 & 87.58 & 69.95 & 65.26 & 63.00 & 52.94 & 100.00 \\
FastV~{\scriptsize\textcolor{gray}{[ECCV'24]}} & 54.10 & 48.70 & 96.90 & 26.50 & 36.70 & 99.75 & 71.01 & 86.30 & 69.88 & 63.75 & 59.93 & 51.85 & 98.15 \\
FitPrune~{\scriptsize\textcolor{gray}{[AAAI'25]}} & 53.20 & 47.90 & 95.80 & 25.80 & 35.20 & 97.51 & 71.11 & 69.77 & 44.34 & 44.35 & 61.73 & 38.20 & 80.17 \\
SparseVLM~{\scriptsize\textcolor{gray}{[ICML'25]}} & 51.50 & 46.30 & 94.20 & 24.90 & 35.90 & 95.66 & 70.46 & 83.97 & 42.76 & 62.15 & 59.80 & 37.62 & 86.20 \\
HiRED~{\scriptsize\textcolor{gray}{[AAAI'25]}} & 50.60 & 45.80 & 93.50 & 24.40 & 36.02 & 94.69 & 70.60 & 86.76 & 69.75 & 64.29 & 60.53 & 52.32 & 98.56 \\
DivPrune~{\scriptsize\textcolor{gray}{[CVPR'25]}} & 48.20 & 44.10 & 91.80 & 23.10 & 35.30 & 91.42 & 70.37 & 86.35 & \textbf{70.32} & 64.72 & 60.00 & 50.81 & 98.06 \\
\textbf{SLA~(ours)} & \textbf{56.10} & \textbf{50.80} & \textbf{101.40} & \textbf{28.60} & \textbf{37.60} & \textbf{104.30} & \textbf{71.55} & \textbf{88.67} & 70.19 & \textbf{65.95} & \textbf{64.27} & \textbf{53.88} & \textbf{101.15} \\
\hline
\end{tabular*}
\caption{Comparison with token pruning methods under 4-shot M-ICL. Left: OpenFlamingo-9B and IDEFICS-9B. Right: LLaVA-NeXT-8B and Qwen3-VL-8B-Instruct. Avg.Rel. is the mean performance relative to Vanilla across the benchmarks.}
\label{tab:pruning}
\vspace{-0.7\baselineskip}
\end{table*}

\begin{table*}[!t]
\noindent\begin{minipage}[t]{\columnwidth}
  \centering
  \setlength{\tabcolsep}{3pt}
  \renewcommand{\arraystretch}{1.22}
  \small
  \resizebox{\columnwidth}{!}{
  \begin{tabular}{lcccc}
  \toprule
    Method &  Attn.FLOPs (G) & Latency (s) & KV Cache(MB) & Avg.Rel \\
  \midrule
  Vanilla
    & 3.82
    & 1.41
    & 172.50
    & 100\% \\
  \midrule
  FastV~{\scriptsize\textcolor{gray}{[ECCV'24]}}
    & 3.17\,{\scriptsize(17.0\%$\downarrow$)}
    & 1.07\,{\scriptsize(24.3\%$\downarrow$)}
    & 152.50\,{\scriptsize(11.6\%$\downarrow$)}
    & 99.0\% \\
  FitPrune~{\scriptsize\textcolor{gray}{[AAAI'25]}}
    & 2.77\,{\scriptsize(27.4\%$\downarrow$)}
    & 0.96\,{\scriptsize(32.1\%$\downarrow$)}
    & 140.50\,{\scriptsize(18.6\%$\downarrow$)}
    & 96.4\% \\
  SparseVLM~{\scriptsize\textcolor{gray}{[ICML'25]}}
    & 2.07\,{\scriptsize(45.7\%$\downarrow$)}
    & 0.81\,{\scriptsize(42.7\%$\downarrow$)}
    & 118.75\,{\scriptsize(31.2\%$\downarrow$)}
    & 92.9\% \\
  HiRED~{\scriptsize\textcolor{gray}{[AAAI'25]}}
    & 1.74\,{\scriptsize(54.4\%$\downarrow$)}
    & 0.67\,{\scriptsize(52.6\%$\downarrow$)}
    & 108.50\,{\scriptsize(37.1\%$\downarrow$)}
    & 91.2\% \\
  \midrule
  \textbf{SLA~(Ours)}
    & \textbf{1.56}\,{\scriptsize(\textbf{59.2\%}$\downarrow$)}
    & \textbf{0.63}\,{\scriptsize(\textbf{55.3\%}$\downarrow$)}
    & \textbf{105.87}\,{\scriptsize(\textbf{38.6\%}$\downarrow$)}
    & \textbf{105.5\%} \\
  \bottomrule
  \end{tabular}
  }
  \caption{Efficiency analysis on OpenFlamingo-9B, averaged over VQAv2, OK-VQA, TextVQA, and COCO Captions. Avg.Rel. denotes performance relative to Vanilla.}
  \label{tab:efficiency}
\end{minipage}\hfill
\begin{minipage}[t]{\columnwidth}

  \centering
  \setlength{\tabcolsep}{2pt}
  \renewcommand{\arraystretch}{1.00}
  \scriptsize
  \resizebox{\columnwidth}{!}{
  \begin{tabular}{lrrrrrr}
  \toprule
  \textbf{Method} & \textbf{MME-RW} & \textbf{OK-VQA} & \textbf{TextVQA} & \textbf{VizWiz} & \textbf{Avg. Rel. (\%)} & \textbf{Keep (\%)}$\downarrow$ \\
  \midrule
  SLA routing only & 53.42 & 71.38 & 88.24 & 70.06 & 100.00& 100.0 \\
  $+$ FastV & 50.65 & 69.01 & 88.19& 69.88 & 97.80& 60.0 \\
  $+$ FitPrune & 38.20 & 70.86 & 72.77 & 54.34& 82.70& 27.7 \\
  $+$ SparseVLM & 47.47 & 69.46 & 83.97 & 62.76& 92.73& 19.1 \\
  $+$ HiRED & 51.32 & 70.11 & 85.37& 69.75 & 97.65& 60.0 \\
  $+$ DivPrune & 52.81 & 71.37 & 88.31& 69.32& 99.47& 60.0 \\
  $+$ \textbf{SLA} & \textbf{53.88} & \textbf{71.55} & \textbf{88.67} & \textbf{70.19}& \textbf{100.44}& \textbf{60.0} \\
  \bottomrule
  \end{tabular}
  }
  \caption{\textbf{Pruning comparison with shared routing.} All methods use the same SLA routing decisions and Keep is the slow-path token retention ratio.}
  \label{tab:shared_router_pruning}
\end{minipage}
\par\vspace{-1.0\baselineskip}
\end{table*}

\subsection{Dynamic Token Pruning Module}
\label{sec:pruning module}

For Slow-path queries, we perform dynamic pruning across cross-attention layers. Motivated by the layer-wise pattern in Sec.~\ref{sec:analysis_token}, SLA preserves the complete visual sequence in early layers, progressively prunes only within a selected intermediate-layer window, and stops pruning before the late layers. The late layers therefore operate on a fixed query-relevant subset without further token loss. Pruning-window boundaries are evaluated in Sec.~\ref{sec:analysis}.

\noindent \textbf{Semantic Similarity.} At intermediate layers $\ell$, we compute the semantic similarity between query and image tokens as follows:
  \begingroup

  \begin{equation}
      s_j^{(\ell)} = \frac{1}{|\mathcal{H}|} \sum_{h \in \mathcal{H}} \left( \frac{1}{T_q} \sum_{i \in \mathcal{Q}} \operatorname{sim}\!\left(\mathbf{q}_i^{(\ell,h)},\,
  \mathbf{k}_j^{(\ell,h)}\right) \right),
      \label{eq:token_score}
  \end{equation}
  \endgroup
  where $\mathcal{Q}$ denotes the last $T_q$ query token positions and $\operatorname{sim}(\cdot,\cdot)$ is cosine similarity. Crucially, at each pruning layer, the semantic scores of the surviving visual tokens are recomputed using the current query representations, allowing the pruning decisions to adapt to the evolving hidden states.

\noindent \textbf{Dynamic pruning.} Let $\mathcal{L}_p=(\ell_1,\ldots,\ell_n)$ be the ordered pruning layers, where $t\in\{1,\ldots,n\}$ indexes the pruning stage. We maintain a cumulative mask $\mathbf{m}^{(\ell)}\in\{0,1\}^{N}$ over the $N$ initial visual tokens. At stage $t$, the active tokens are $\mathcal{V}_t=\{j\mid m_j^{(\ell_t-1)}=1\}$. Their semantic similarity scores are normalized to measure redundancy:
  \begingroup

  \begin{equation}
      p_j^{(t)}
      = \frac{\exp\!\left(s_j^{(\ell_t)}/T_s\right)}
      {\sum_{u\in\mathcal{V}_t}\exp\!\left(s_u^{(\ell_t)}/T_s\right)}.
  \label{eq:layer_distribution}
  \end{equation}
  With temperature $T_s$, score concentration is measured by
  \begingroup

  \nopagebreak[4]
  \begin{equation}
      D_t
      = 1+\frac{\sum_{j\in\mathcal{V}_t}p_j^{(t)}\log p_j^{(t)}}
      {\log |\mathcal{V}_t|}.
  \label{eq:layer_redundancy}
  \end{equation}
  \endgroup
  The redundancy score $D_t\in[0,1]$ is one minus the normalized entropy. A larger $D_t$ indicates that relevance is concentrated on fewer tokens and therefore permits stronger pruning. Accordingly, the layer-wise retention ratio is determined by
  \begin{equation}
      \alpha_t
      = \frac{\exp[\gamma(D_t-\mu)]}
      {\exp[\gamma(D_t-\mu)]+n-t},
      \qquad
      \rho_t
      = \left(\frac{r}{R_{t-1}}\right)^{\alpha_t}.
  \label{eq:cascading}
  \end{equation}
  \endgroup
  Here, $R_{t-1}$ is the cumulative retention before stage $t$, $r$ is the target final retention, $\mu$ is a reference redundancy level, and $\gamma$ controls adaptation strength. We retain the top $k_t=\lceil|\mathcal{V}_t|\rho_t\rceil$ tokens and update $R_t=R_{t-1}\rho_t$, with $R_0=1$. Since $\alpha_n=1$, the final stage gives $R_n=r$; after rounding, we set $k_n=\lceil rN\rceil$. When $D_t=\mu$ at all stages, the formulation recovers uniform cascading with $\rho_t=r^{1/n}$. Pruned tokens remain inactive in all subsequent layers. Thus, both token identities and retention ratios adapt across layers under the same budget.

  \subsection{Overview of our Framework}
  \label{sec:overview}

SLA first performs a lightweight zero-shot pass to estimate $U(\hat{Q})$. Low-uncertainty queries directly return this prediction without demonstration retrieval; high-uncertainty queries retrieve $N$ demonstrations and enable M-ICL. On the latter path, the complete visual sequence is preserved in early layers, progressively pruned within the selected intermediate-layer window, and kept unchanged throughout the late layers.

\section{Experiment}

\subsection{Experimental Setup}

\noindent \textbf{Benchmarks, Models, and Evaluation.} Following each benchmark's metric and protocol, we evaluate SLA on eight multimodal benchmarks: VQAv2~\cite{vqa2v}, OK-VQA~\cite{okvqa}, MS-COCO Captions~\cite{coco}, VizWiz~\cite{vizwiz}, TextVQA~\cite{textvqa}, GQA~\cite{GQA}, MMStar~\cite{MMstar}, and MME-RealWorld~\cite{mme_realworld}, using four LVLMs: OpenFlamingo-9B~\cite{openflamingo}, IDEFICS-9B~\cite{IDEFICS}, LLaVA-NeXT-8B~\cite{li2024llava}, and Qwen3-VL-8B-Instruct~\cite{qwen3}.

\noindent \textbf{Implementation Details.}
For pruning comparisons, all methods use a base target retention ratio of $r{=}0.60$ when an equivalent control is available. Because routing is integral to SLA, $r$ constrains only Slow-path M-ICL samples. Therefore, Table~\ref{tab:pruning} compares complete inference policies. Efficiency baselines use their recommended configurations, while context-selection variants share identical retrieved demonstrations.
SLA estimates uncertainty from at most $T{=}5$ zero-shot tokens. We set $\tau{=}0.20$ for OpenFlamingo-9B and IDEFICS-9B, $\tau{=}0.015$ for Qwen3-VL-8B-Instruct, and $\tau{=}0.02$ for LLaVA-NeXT-8B. All experiments, including latency measurements, are conducted in FP32 on four NVIDIA GeForce RTX 4090 GPUs with batch size 1.

\subsection{Main Results.}
\noindent\textbf{End-to-end performance comparison.}
Table~\ref{tab:pruning} shows that SLA achieves the best 4-shot M-ICL results on all benchmarks for OpenFlamingo-9B, IDEFICS-9B, and LLaVA-NeXT-8B, and on five of six for Qwen3-VL-8B-Instruct. Comparisons with CATP use the two overlapping 7B backbones, as no official implementation is available. Settings and results are provided in Supplementary Sec.~A.3.

\noindent\textbf{Efficiency and pruning effectiveness.}
On OpenFlamingo-9B, SLA reduces Attention-FLOPs, latency, and KV cache by 59.2\%, 55.3\%, and 38.6\%, respectively, while retaining 105.5\% relative performance, as shown in Table~\ref{tab:efficiency}. With identical Fast/Slow routing across methods, SLA retains 60.0\% of Slow-path visual tokens and increases Avg. Rel. from 100.00\% to 100.44\%, outperforming all matched-retention baselines in Table~\ref{tab:shared_router_pruning}.

\noindent\textbf{Performance across shot settings.}
With Similarity and RICES, SLA improves 32 of 32 model--dataset--shot combinations across 4/8/16/32 shots. Table~\ref{tab:two_results} shows that RICES + SLA raises OpenFlamingo-9B TextVQA/MSCOCO scores from 26.31/109.12 to 28.73/110.47 at 32 shots. Supplementary Sec.~A.2 shows similar trends for IDEFICS-9B.

\subsection{Ablation Study}

Table~\ref{tab:ablation1} evaluates routing and pruning using Qwen3-VL-8B. Under the 4-shot setting, SLA improves TextVQA/MMStar accuracy by 1.09/1.27 percentage points and reduces latency by 76.0\%/49.3\% relative to the baseline, while maintaining comparable accuracy (87.58\% vs. 87.63\%). Under the 16-shot setting, the corresponding accuracy gains are 1.12/1.10 points, with latency reductions of 82.1\%/72.0\%. These results demonstrate that pruning provides complementary and lossless acceleration by further reducing the cost of the remaining Slow-path calls. Additional cross-model ablations are provided in Supplementary Sec.~A.5.

\begin{table}[!t]
\centering
\setlength{\tabcolsep}{2pt}
\scriptsize
\resizebox{\columnwidth}{!}{
\begin{tabular}{l cccc cccc}
\toprule
\multicolumn{1}{l}{\multirow{2}{*}{\textbf{Method}}}
& \multicolumn{4}{c}{\textbf{TextVQA}}
& \multicolumn{4}{c}{\textbf{MSCOCO (CIDEr)}} \\
\cmidrule(lr){2-5}\cmidrule(lr){6-9}
& 4 & 8 & 16 & 32
& 4 & 8 & 16 & 32 \\

\midrule
OpenFlamingo-9B
& 28.22 & 29.33 & 28.30 & 26.80
& 99.82 & 96.81 & 99.44 & 100.53 \\
\midrule

+ Similarity
& 29.40 & 30.60 & 29.50 & 27.60
& 102.10 & 98.80 & 102.60 & 105.30 \\

+ Similarity +SLA
& 31.58 & 32.91 & 30.85 & 28.51
& 106.39 & 104.19 & 105.18 & 106.13 \\

\cmidrule(lr){1-9}

+ RICES
& 27.32 & 29.20 & 28.40 & 26.31
& 103.45 & 99.74 & 105.76 & 109.12 \\

+ RICES + SLA
& \textbf{32.15} & \textbf{33.52} & \textbf{31.24} & \textbf{28.73}
& \textbf{109.24} & \textbf{104.63} & \textbf{108.34} & \textbf{110.47} \\
\bottomrule
\end{tabular}
}
\captionsetup{skip=4pt}
\caption{Compatibility with context selection methods under 4-, 8-, 16-, and 32-shot settings. IDEFICS-9B results are provided in Supplementary Sec.~A.2.}
\label{tab:two_results}
\vspace{4pt}
\end{table}

\begin{table}[!t]
  \centering
  \setlength{\tabcolsep}{2pt}
  \scriptsize
  \resizebox{\columnwidth}{!}{
  \begin{tabular}{l c c c cc cc}
  \toprule
  \multirow{2}{*}{\textbf{Model}} & \multirow{2}{*}{\textbf{Shot}} & \multirow{2}{*}{\textbf{Routing}} & \multirow{2}{*}{\textbf{Pruning}}
  & \multicolumn{2}{c}{\textbf{TextVQA}}
  & \multicolumn{2}{c}{\textbf{MMStar}} \\
  \cmidrule(lr){5-6}\cmidrule(lr){7-8}
  & & & & \textbf{Acc. (\%)} & \textbf{Latency (s)}
  & \textbf{Acc. (\%)} & \textbf{Latency (s)} \\
  \midrule
  \multirow{8}{*}{Qwen3-VL-8B}
  & \multirow{4}{*}{4-shot}
  & \xmark & \xmark & 87.58 & 2.452 & 63.00 & 0.555 \\
  & & \cmark & \xmark & 88.62 & 0.629 & 64.20 & 0.292 \\
  & & \xmark & \cmark & 87.63 & 2.137 & 63.21 & 0.519 \\
  & & \cmark & \cmark & \textbf{88.67} & \textbf{0.588} & \textbf{64.27} & \textbf{0.281} \\
  \cmidrule(lr){2-8}
  & \multirow{4}{*}{16-shot}
  & \xmark & \xmark & 87.77 & 9.406 & 64.27 & 2.353 \\
  & & \cmark & \xmark & 88.87 & 1.857 & 65.07 & 0.717 \\
  & & \xmark & \cmark & 87.75 & 8.289 & 64.47 & 1.761 \\
  & & \cmark & \cmark & \textbf{88.89} & \textbf{1.683} & \textbf{65.37} & \textbf{0.660} \\

  \bottomrule
  \end{tabular}
  }
  \captionsetup{skip=4pt}
  \caption{Component ablation on TextVQA and MMStar using Qwen3-VL-8B-Instruct. Latency is reported per sample.}
  \label{tab:ablation1}
  \end{table}

\subsection{Different Model Settings}

\begin{table}[!t]
  \centering
  \setlength{\tabcolsep}{1.8pt}
  \renewcommand{\arraystretch}{0.70}
  \scriptsize
  \begin{tabular*}{\columnwidth}{@{\extracolsep{\fill}}lcc@{\hspace{5pt}}lcc@{}}
  \toprule
  \multicolumn{3}{c}{\textbf{Uncertainty Estimation}} &
  \multicolumn{3}{c}{\textbf{Visual Token Pruning}} \\
  \cmidrule(lr){1-3}\cmidrule(lr){4-6}
  \textbf{Method} & \textbf{Acc.} & \textbf{GFLOPs} &
  \textbf{Method} & \textbf{Acc.} & \textbf{GFLOPs} \\
  \midrule
  Context Entropy       & 48.50 & 2.185 & L2 Norm             & 52.82 & 1.591 \\
  Max Probability       & 54.00 & 2.534 & Attention Ranking   & 52.89 & 1.891 \\
  Length-norm Entropy   & 52.50 & 2.478 & Diversity Clustering& 52.14 & 1.993 \\
  \textbf{Sample Uncert. (Ours)} & \textbf{54.41} & \textbf{1.560} & \textbf{Semantic Sim. (Ours)} & \textbf{54.41} & \textbf{1.560} \\
  \bottomrule
  \end{tabular*}
  \captionsetup{skip=4pt}
  \caption{Uncertainty estimators (left) and visual-token pruning strategies (right) on VQAv2 with 4-shot OpenFlamingo-9B. Vanilla: 53.52\% accuracy and 3.83 GFLOPs.}
  \label{tab:ablation}
\end{table}

\noindent \textbf{Uncertainty estimation.}
Table~\ref{tab:ablation} compares sample uncertainty with Context Entropy~\cite{semantic_similarity}, Max Probability~\cite{Max_Probability}, and Length-normalized Entropy~\cite{Length-norm_Entropy}. Sample uncertainty achieves the highest accuracy (54.41\%) with the lowest cost (1.56 GFLOPs), supporting its effectiveness for adaptive routing.

\noindent \textbf{Visual token pruning.}
We compare semantic similarity with L2 Norm~\cite{L2_norm}, attention ranking~\cite{fastv}, and diversity clustering~\cite{Divprune_diversity}. Semantic similarity again achieves 54.41\% accuracy at 1.56 GFLOPs, indicating that it better preserves query-relevant visual information during pruning.

\subsection{Hyperparameter and Qualitative Analyses}
  \label{sec:hyperparameter}

\begin{figure}[t!]
    \centering
    \includegraphics[width=\linewidth]{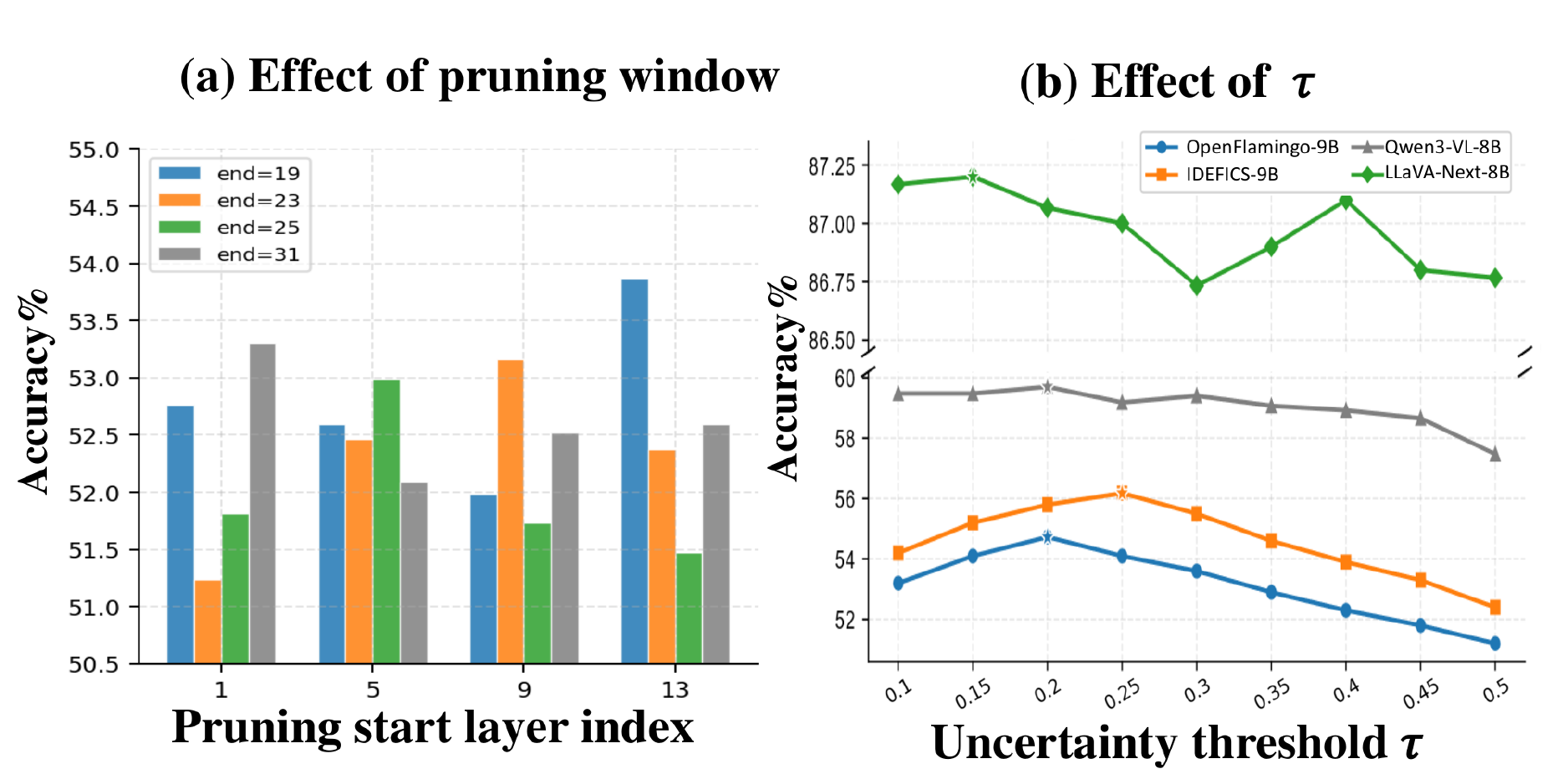}
\caption{Hyperparameter analyses on VQAv2: (a) pruning layer selection; (b) uncertainty threshold $\tau$. Qwen3-VL-8B-Instruct and LLaVA-NeXT-8B thresholds are plotted with a $10\times$ x-axis rescaling for visualization only.}
    \label{fig:placeholder}
    \includegraphics[width=1\linewidth]{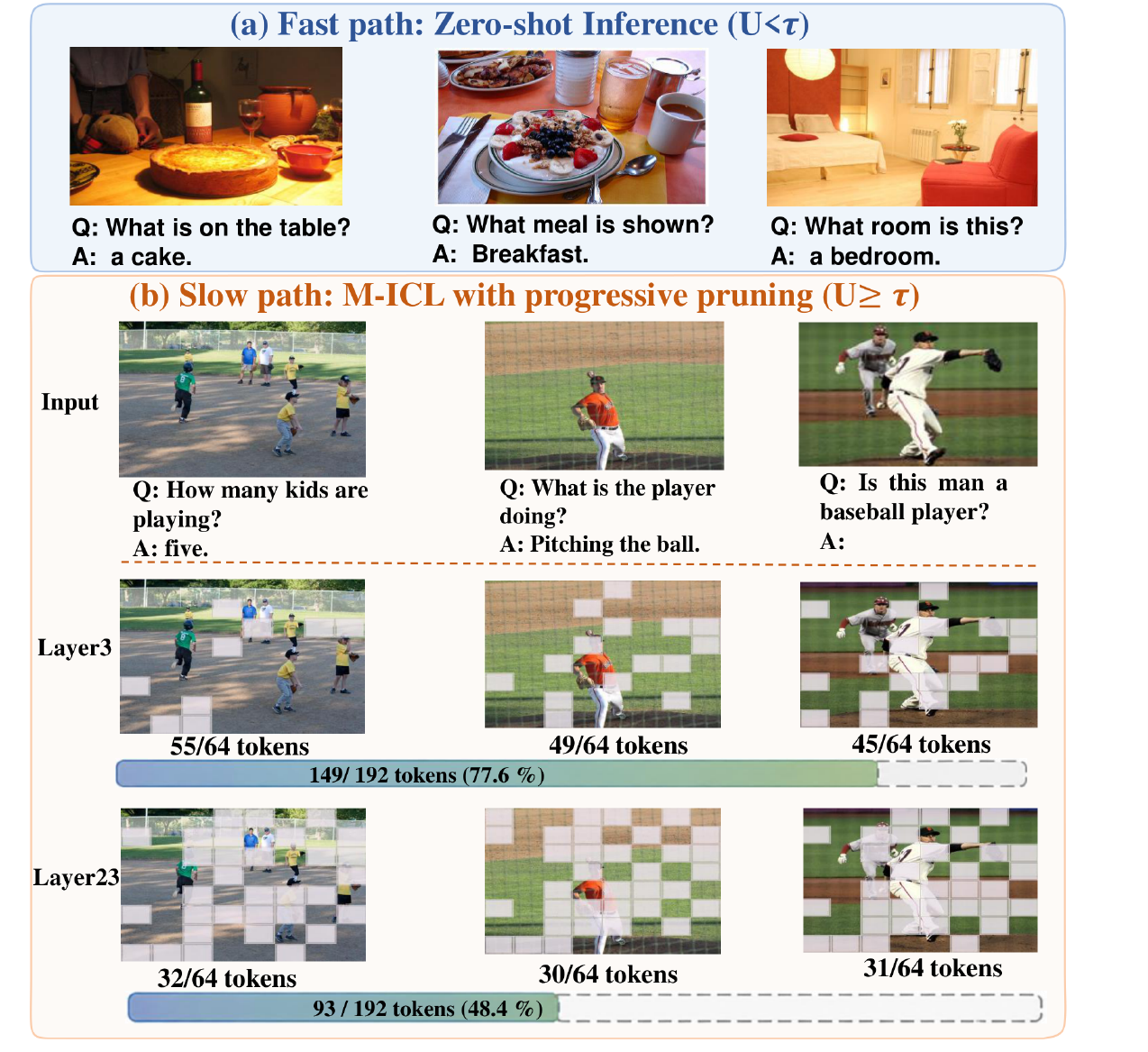}
    \caption{SLA inference paths: zero-shot inference for easy queries and M-ICL with progressive visual-token pruning across layers for hard queries.}
    \label{fig:placeholder6}
\end{figure}

As shown in Fig.~\ref{fig:placeholder}(a), pruning layers 13--19 performs best, while earlier or broader windows degrade performance. Stable $\tau$ ranges are $0.15$--$0.25$ for OpenFlamingo-9B and IDEFICS-9B, and $0.015$--$0.025$ for Qwen3-VL-8B-Instruct and LLaVA-NeXT-8B. We select one operating point per model family using multiple validation datasets and freeze it across benchmarks. Supplementary Sec.~A.6 provides calibration details. Smaller $\tau$ routes more queries to M-ICL, whereas larger $\tau$ favors zero-shot inference and may skip useful demonstrations. Figure~\ref{fig:placeholder6} illustrates zero-shot routing for easy queries and M-ICL with progressive layer-wise token pruning for hard queries.

\section{Conclusion}
\label{sec:conclusion}

{
In this paper, we focus on improving the efficiency of multimodal in-context learning models in a training-free manner. We empirically show that standard M-ICL suffers from considerable redundancy at both the sample and layer levels: in-context demonstrations are unnecessary for easy samples and visual redundancy varies across layers. Based on these findings, we propose a new Sample- and Layer-adaptive Acceleration (SLA) framework that can effectively perform zero-shot inference for simple queries and reduce redundant visual computation for harder ones via layer-adaptive token pruning. SLA is training-free and compatible with diverse M-ICL models, providing a practical acceleration framework and a foundation for further research on efficient multimodal in-context learning.\par}

\end{sloppypar}

\section*{Acknowledgments}
This work was supported by the Fundamental Research Funds for the Central Universities.

\FloatBarrier

\clearpage
\setcounter{section}{0}
\setcounter{subsection}{0}
\setcounter{figure}{0}
\setcounter{table}{0}
\setcounter{equation}{0}
\setcounter{algorithm}{0}
\setcounter{footnote}{0}
\renewcommand{\thesection}{\Alph{section}}
\renewcommand{\thesubsection}{\thesection.\arabic{subsection}}
\setlength{\textfloatsep}{20pt plus 2pt minus 4pt}
\twocolumn[\vbox to 2.25in{%
  \hsize\textwidth
  \linewidth\hsize
  \vskip 0.625in
  \centering
  {\LARGE\bfseries Supplementary Material\par}
  \vskip 0.12in
  {\large SLA: Sample- and Layer-Adaptive Acceleration for\par
  Multimodal In-Context Learning Models\par}
  \vskip 0.10in
  {\normalsize Wenbo Li, Ji Ma, Wei Suo, Peng Wang\par}
  \vfil
}]
\flushbottom

\section{Additional Results and Controlled Analyses}

\subsection{Choice of the 4-Shot Slow-Path Budget}

SLA formulates sample adaptation as deciding whether a query requires in-context demonstrations under a controlled Slow-path context budget. We keep the number of demonstrations fixed once M-ICL is activated so that routing and pruning methods can be compared under the same context length. To determine this budget, we evaluate OpenFlamingo-9B on VQAv2 with $N\in\{4,8,16,32\}$ RICES-retrieved demonstrations while keeping the retrieval and decoding configurations unchanged.

\begin{figure}[t]
    \centering
    \includegraphics[width=\columnwidth,height=0.65\columnwidth]{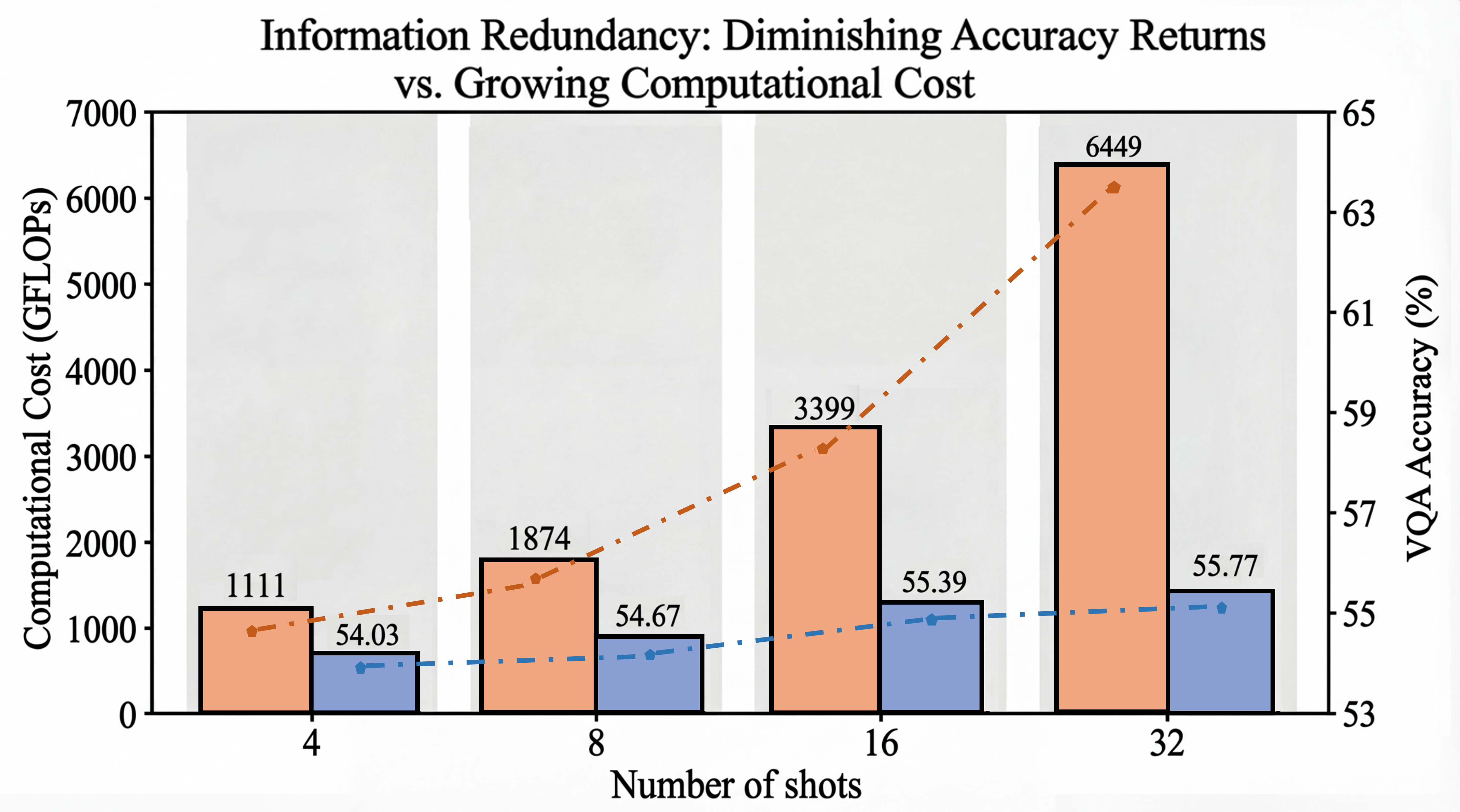}
    \caption{Performance--Computation trade-off for different numbers of in-context demonstrations on VQAv2 using OpenFlamingo-9B. Performance exhibits diminishing returns as the number of shots increases, while full-model computational cost grows rapidly.}
\label{fig:supp_shot_tradeoff}
\end{figure}

As shown in Fig.~\ref{fig:supp_shot_tradeoff}, increasing the context from 4 to 32 shots improves performance from 54.03\% to 55.77\%, whereas the full-model computational cost increases from 1,111 to 6,449 GFLOPs. Thus, the 32-shot setting requires $5.80\times$ the computation of 4-shot inference for an absolute gain of only 1.74 points. The marginal performance gain also decreases as the context grows: 0.64 points from 4 to 8 shots, 0.72 points from 8 to 16 shots, and 0.38 points from 16 to 32 shots, despite increasingly larger computational increments. We therefore adopt \textbf{4-shot inference} as a cost-effective and controlled Slow-path operating point throughout the primary pruning experiments.

\subsection{Additional Context-Selection Results}

We complement the OpenFlamingo-9B results in the main paper with the same compatibility evaluation on IDEFICS-9B. The SLA-enhanced variants use the same context-selection settings as their corresponding baselines.

\begin{table}[!t]
\centering
\caption{Additional compatibility results on IDEFICS-9B under 4-, 8-, 16-, and 32-shot settings.}
\label{tab:supp_idefics_context_selection}
\setlength{\tabcolsep}{2pt}
\scriptsize
\resizebox{\columnwidth}{!}{%
\begin{tabular}{l cccc cccc}
\toprule
\multicolumn{1}{l}{\multirow{2}{*}{\textbf{Method}}}
& \multicolumn{4}{c}{\textbf{TextVQA}}
& \multicolumn{4}{c}{\textbf{MSCOCO (CIDEr)}} \\
\cmidrule(lr){2-5}\cmidrule(lr){6-9}
& 4 & 8 & 16 & 32
& 4 & 8 & 16 & 32 \\
\midrule
IDEFICS-9B
& \textbf{27.63} & 27.21 & 27.71 & 27.39
& 96.45 & 100.85 & 103.96 & 105.02 \\
\midrule
+ Similarity
& 26.50 & 27.00 & 27.40 & 27.80
& 98.90 & 104.10 & 107.20 & 108.60 \\
+ Similarity + SLA
& 26.80 & 27.56 & 27.88 & 28.12
& 101.09 & 104.50 & 107.50 & 109.00 \\
\cmidrule(lr){1-9}
+ RICES
& 25.68 & 26.67 & 27.31 & 27.18
& 91.20 & 102.58 & 108.93 & 111.02 \\
+ RICES + SLA
& 27.14 & \textbf{27.96} & \textbf{28.14} & \textbf{28.41}
& \textbf{101.83} & \textbf{108.74} & \textbf{112.38} & \textbf{113.84} \\
\bottomrule
\end{tabular}%
}
\end{table}

\subsection{Comparison with CATP}

We further compare SLA with CATP (Contextually Adaptive Token Pruning for Efficient and Enhanced Multimodal In-Context Learning) on the overlapping benchmarks reported by CATP. Table~\ref{tab:supp_catp_comparison} is a benchmark- and protocol-aligned cross-paper reference rather than a fully controlled head-to-head comparison. For SLA, we follow CATP's documented 4-shot setting on the same model variants, validation-query splits, training-split random ICD sampling, benchmarks, and task metrics. The Vanilla and CATP rows are taken from the CATP paper, while the SLA rows report our current evaluation. At the time of our evaluation, no official CATP implementation was publicly available, so CATP could not be re-executed in our pipeline. Avg. is computed as the arithmetic mean over VizWiz, GQA, MMStar, and MME-RealWorld.

\begin{table}[!t]
\centering
\caption{Benchmark- and protocol-aligned cross-paper reference with CATP on overlapping 4-shot benchmarks. Vanilla and CATP are reported numbers from the CATP paper; SLA reports our evaluation under the documented CATP protocol. This is not a matched compute or latency comparison. Avg. is the arithmetic mean over the four benchmarks.}
\label{tab:supp_catp_comparison}
\setlength{\tabcolsep}{2.5pt}
\scriptsize
\resizebox{\columnwidth}{!}{%
\begin{tabular}{llccccc}
\toprule
\textbf{Model} & \textbf{Method} & \textbf{VizWiz} & \textbf{GQA} & \textbf{MMStar} & \textbf{MME-RW} & \textbf{Avg.} \\
\midrule
\multirow{3}{*}{LLaVA-NeXT-7B}
& Vanilla (CATP paper) & 40.20 & 65.70 & 37.50 & 34.20 & 44.40 \\
& CATP (CATP paper) & 40.00 & \textbf{65.90} & 37.20 & 34.40 & 44.38 \\
& SLA (ours) & \textbf{40.38} & 65.18 & \textbf{38.93} & \textbf{34.52} & \textbf{44.75} \\
\midrule
\multirow{3}{*}{Qwen2.5-VL-7B}
& Vanilla (CATP paper) & 54.90 & 73.00 & 61.80 & 63.00 & 63.18 \\
& CATP (CATP paper) & 55.30 & \textbf{73.60} & 61.20 & 62.50 & 63.15 \\
& SLA (ours) & \textbf{58.15} & 73.13 & \textbf{63.21} & \textbf{65.41} & \textbf{64.98} \\
\bottomrule
\end{tabular}%
}
\end{table}

\noindent\textbf{Protocol limitation.}
Because no official CATP implementation was publicly available, we could not jointly control the exact ICD identities and order for each query, target pruning budget, sample-routing policy, hardware, or latency-measurement protocol. Table~\ref{tab:supp_catp_comparison} should therefore be interpreted only as a benchmark-aligned cross-paper reference, not as a fully controlled accuracy, compute, or latency comparison.

Under the aligned benchmark protocol, SLA obtains higher reported scores on VizWiz, MMStar, and MME-RealWorld for both model families, while CATP remains stronger on GQA. The table therefore illustrates complementary dataset-level behavior, not overall superiority. Since routing, effective retention, and runtime conditions are not matched, we do not use this cross-paper comparison to claim Pareto dominance over CATP.

\subsection{Relation to Adaptive LVLM Token Pruning}

Recent adaptive token-pruning methods for general LVLM inference are closely related but address a different setting. ATP-LLaVA already establishes instance- and layer-adaptive visual-token pruning for standard LVLM inference by learning adaptive pruning thresholds for each input and decoder layer~\citep{ye2024atpllava}. GlimpsePrune performs input-dependent pruning with a lightweight glimpse-based module before answer generation, targeting efficient high-resolution LVLM inference and free-form VQA~\citep{zeng2025glimpseprune}.

Accordingly, we do not claim instance- or layer-adaptive pruning in isolation as a novel contribution. SLA's novelty is specifically the training-free, M-ICL-oriented integration of sample-level invocation routing with Slow-path layer-adaptive pruning under demonstration-conditioned inference. Unlike general LVLM pruning, the first decision is whether a query should invoke M-ICL at all; token retention is then adapted only for the remaining Slow-path queries. SLA uses zero-shot uncertainty for routing and semantic similarity for pruning without learning an additional module or fine-tuning the backbone, making it applicable across M-ICL contexts and demonstration-selection strategies.

We do not include ATP-LLaVA or GlimpsePrune in the empirical comparison because their original evaluations target general LVLM inference rather than the M-ICL setting. In addition, no official public ATP-LLaVA implementation is available for direct reproduction in our M-ICL pipeline. GlimpsePrune provides an official implementation, but its training-based glimpse module and pre-generation pruning setup are not protocol-matched to demonstration-conditioned M-ICL inference.

\subsection{Component Ablation on OpenFlamingo and LLaVA}

In addition to the Qwen3-VL-8B component ablations reported in the main paper, Table~\ref{tab:supp_cross_model_ablation} provides complementary ablations on OpenFlamingo-9B with VQAv2 under 4-, 8-, and 16-shot settings, and on LLaVA-NeXT-8B with TextVQA and MMStar under 4- and 16-shot settings.

\begin{table}[!t]
\centering
\caption{Ablation study of SLA components on OpenFlamingo-9B and LLaVA-NeXT-8B. ``Routing'' denotes the uncertainty-guided routing module, ``Pruning'' denotes the dynamic token-pruning module, and Fast Rate denotes the proportion of samples handled under the zero-shot setting.}
\label{tab:supp_cross_model_ablation}
\setlength{\tabcolsep}{2.5pt}
\scriptsize
\resizebox{\columnwidth}{!}{%
\begin{tabular}{llccccc}
\toprule
\textbf{Model} & \textbf{Dataset} & \textbf{Shot} & \textbf{Routing} & \textbf{Pruning} & \textbf{Score}$\uparrow$ & \textbf{Fast Rate} \\
\midrule
\multirow{12}{*}{OpenFlamingo-9B}
& \multirow{12}{*}{VQAv2}
& \multirow{4}{*}{4-shot}
& $\times$ & $\times$ & 53.62 & 0\% \\
& & & $\checkmark$ & $\times$ & 53.89 & 22\% \\
& & & $\times$ & $\checkmark$ & 54.01 & 0\% \\
& & & $\checkmark$ & $\checkmark$ & \textbf{54.41} & 22\% \\
\cmidrule(lr){3-7}
& & \multirow{4}{*}{8-shot}
& $\times$ & $\times$ & 53.74 & 0\% \\
& & & $\checkmark$ & $\times$ & 54.03 & 22\% \\
& & & $\times$ & $\checkmark$ & 53.95 & 0\% \\
& & & $\checkmark$ & $\checkmark$ & \textbf{54.88} & 22\% \\
\cmidrule(lr){3-7}
& & \multirow{4}{*}{16-shot}
& $\times$ & $\times$ & 54.06 & 0\% \\
& & & $\checkmark$ & $\times$ & 54.21 & 22\% \\
& & & $\times$ & $\checkmark$ & 53.76 & 0\% \\
& & & $\checkmark$ & $\checkmark$ & \textbf{55.46} & 22\% \\
\midrule
\multirow{16}{*}{LLaVA-NeXT-8B}
& \multirow{8}{*}{TextVQA}
& \multirow{4}{*}{4-shot}
& $\times$ & $\times$ & 71.98 & 0.0\% \\
& & & $\checkmark$ & $\times$ & 72.42 & 10.5\% \\
& & & $\times$ & $\checkmark$ & 72.21 & 0.0\% \\
& & & $\checkmark$ & $\checkmark$ & \textbf{72.75} & 10.5\% \\
\cmidrule(lr){3-7}
& & \multirow{4}{*}{16-shot}
& $\times$ & $\times$ & 70.78 & 0.0\% \\
& & & $\checkmark$ & $\times$ & 71.26 & 10.5\% \\
& & & $\times$ & $\checkmark$ & 70.61 & 0.0\% \\
& & & $\checkmark$ & $\checkmark$ & \textbf{71.54} & 10.5\% \\
\cmidrule(lr){2-7}
& \multirow{8}{*}{MMStar}
& \multirow{4}{*}{4-shot}
& $\times$ & $\times$ & 39.47 & 0.0\% \\
& & & $\checkmark$ & $\times$ & 40.08 & 31.1\% \\
& & & $\times$ & $\checkmark$ & 39.31 & 0.0\% \\
& & & $\checkmark$ & $\checkmark$ & \textbf{40.53} & 31.1\% \\
\cmidrule(lr){3-7}
& & \multirow{4}{*}{16-shot}
& $\times$ & $\times$ & 37.81 & 0.0\% \\
& & & $\checkmark$ & $\times$ & 39.22 & 31.1\% \\
& & & $\times$ & $\checkmark$ & 36.19 & 0.0\% \\
& & & $\checkmark$ & $\checkmark$ & \textbf{39.75} & 31.1\% \\
\bottomrule
\end{tabular}%
}
\end{table}

Table~\ref{tab:supp_cross_model_ablation} shows consistent gains from combining routing and pruning across model families. On OpenFlamingo-9B/VQAv2, complete SLA improves the score from 53.62 to 54.41 in the 4-shot setting, from 53.74 to 54.88 in the 8-shot setting, and from 54.06 to 55.46 in the 16-shot setting, while routing 22\% of samples to the zero-shot Fast path. On LLaVA-NeXT-8B, complete SLA improves TextVQA from 71.98 to 72.75 and MMStar from 39.47 to 40.53 in the 4-shot setting. Under 16 shots, it improves TextVQA from 70.78 to 71.54 and MMStar from 37.81 to 39.75. These results indicate that the routing and pruning components remain effective across different multimodal architectures, datasets, and context lengths.

\subsection{Threshold Calibration and Cross-Dataset Transfer}
\label{sec:supp_threshold_calibration}

We use two distinct threshold-selection protocols. The main-paper results use model-family calibration on a multi-dataset pool constructed from held-out validation samples of OK-VQA, TextVQA, VizWiz, GQA, MMStar, and MME-RealWorld. Specifically, we sweep $\tau$ and select a single operating point in the stable macro-averaged accuracy--efficiency region across these datasets, as shown by the threshold-sensitivity analysis in the main paper. This procedure gives $\tau=0.20$ for OpenFlamingo-9B and IDEFICS-9B, $\tau=0.015$ for Qwen3-VL-8B, and $\tau=0.02$ for LLaVA-NeXT-8B. The reported evaluation/test splits are not inspected during calibration. This protocol supports a shared threshold across benchmarks, but it is not a strict source-to-target transfer setting because the validation pool includes held-out samples from the target benchmark family. The numerical scale of predictive entropy is model-dependent because architectures differ in tokenization, output calibration, and logit distributions. Therefore, we do not assume that one numerical threshold transfers unchanged across model families.

After this model-family calibration, the selected threshold is frozen across datasets and shot settings: we do not tune $\tau$ separately for each benchmark. In particular, the Qwen3-VL-8B threshold $\tau=0.015$ is jointly selected from the multi-dataset validation pool and then applied unchanged to OK-VQA, TextVQA, VizWiz, GQA, MMStar, and MME-RealWorld. Its consistent behavior across the six benchmarks therefore demonstrates the robustness of a shared threshold rather than per-dataset tuning. Accordingly, SLA is \emph{training-free but calibration-dependent}: it requires no parameter updates, but a lightweight threshold calibration is generally needed when moving to a new model family.

We additionally report a stricter source-to-target transfer check for Qwen3-VL-8B below. In that separate protocol, $\tau=0.015$ is selected using only a disjoint VQAv2 calibration subset. This value matches the pooled-calibration operating point, but the calibration source is different and uses no validation labels from the six target benchmarks.

\subsubsection{Frozen-Threshold Transfer Across Datasets}
\label{sec:supp_fixed_threshold_transfer}

To test whether the router can transfer without target-domain calibration, we use the VQAv2-only protocol described above. The Qwen3-VL-8B threshold $\tau=0.015$ is selected once on the disjoint VQAv2 calibration subset and then applied unchanged to all six target benchmarks. Unlike the pooled protocol used for the main results, this check uses no validation labels from OK-VQA, TextVQA, VizWiz, GQA, MMStar, or MME-RealWorld. We perform no leave-one-dataset-out sweep and use no target-test labels for threshold selection. Table~\ref{tab:supp_fixed_threshold_transfer} reports the resulting Fast-path rate together with the complete SLA score and a routing-only counterpart that uses the same cached zero-shot predictions and Fast/Slow assignments but disables Slow-path token pruning. Thus, the comparison isolates whether the fixed router remains usable across datasets and whether pruning preserves the routed prediction quality.

\begin{table}[t]
\centering
\caption{Cross-dataset behavior under the separate VQAv2-only frozen-threshold protocol. The threshold $\tau=0.015$ is calibrated once on a disjoint VQAv2 subset and then applied unchanged to all target benchmarks. Rel. is SLA performance relative to routing only. Fast is the fraction of queries returned by the zero-shot path.}
\label{tab:supp_fixed_threshold_transfer}
\setlength{\tabcolsep}{3pt}
\scriptsize
\resizebox{\columnwidth}{!}{%
\begin{tabular}{lcccc}
\toprule
\textbf{Dataset} & \textbf{Routing only} & \textbf{SLA} & \textbf{Rel. (\%)} & \textbf{Fast (\%)} \\
\midrule
OK-VQA   & 71.38 & 71.55 & 100.24 & 48.8 \\
TextVQA  & 88.24 & 88.67 & 100.49 & 84.0 \\
VizWiz   & 70.06 & 70.19 & 100.19 & 52.0 \\
GQA      & 65.98 & 65.95 &  99.95 & 68.6 \\
MMStar   & 64.20 & 64.20 & 100.00 & 69.0 \\
MME-RW   & 53.42 & 53.86 & 100.82 & 65.6 \\
\midrule
Average  & 68.88 & 69.07 & 100.28 & 64.6 \\
\bottomrule
\end{tabular}%
}
\end{table}

The fixed VQAv2-only threshold yields Fast-path rates from 48.8\% to 84.0\% without dataset-specific adjustment. More importantly, SLA retains 99.95--100.82\% of routing-only performance on every benchmark and reaches 100.28\% on average. These results provide an additional source-to-target transfer check beyond the pooled calibration used for the main tables. Changes to the model family, prompt format, decoding procedure, or target domain can shift this scale and may require lightweight recalibration on a held-out pool.

\subsection{Shared-Router Pruning Comparison}

To compare pruning methods under identical Fast/Slow assignments, we fix the Qwen3-VL-8B entropy router at the main-results pooled-calibration threshold $\tau=0.015$ for all variants. All variants share the same zero-shot predictions, routing decisions, and Fast-path outputs. Slow-path predictions are evaluated over multiple random seeds, and the reported results are averaged across seeds. For every seed and query, all variants use exactly the same 4-shot demonstration identities and order. The routing-only baseline uses the shared router without token pruning, while FastV, FitPrune, SparseVLM, HiRED, DivPrune, and SLA apply their pruning strategies to the same Slow-path subset. Thus, the comparison is fully paired at the query level and controls both routed context allocation and demonstration composition.

\begin{table}[!t]
\centering
\caption{Shared-router pruning comparison on Qwen3-VL-8B in the 4-shot setting. Keep reports the final Slow-path visual-token fraction after pruning.}
\label{tab:supp_routing_pruning}
\setlength{\tabcolsep}{2pt}
\scriptsize
\resizebox{\columnwidth}{!}{%
\begin{tabular}{lcccccc}
\toprule
\textbf{Method} & \textbf{MME-RW} & \textbf{OK-VQA} & \textbf{TextVQA} & \textbf{VizWiz} & \textbf{Avg. Rel. (\%)} & \textbf{Keep (\%)}$\downarrow$ \\
\midrule
Routing only & 53.42 & 71.38 & 88.24 & 70.06 & 100.00 & 100.0 \\
$+$ FastV & 50.65 & 69.01 & 88.19 & 69.88 & 97.80 & 60.0 \\
$+$ FitPrune & 38.20 & 70.86 & 72.77 & 54.34 & 82.70 & 27.7 \\
$+$ SparseVLM & 47.47 & 69.46 & 83.97 & 62.76 & 92.73 & 19.1 \\
$+$ HiRED & 51.32 & 70.11 & 85.37 & 69.75 & 97.65 & 60.0 \\
$+$ DivPrune & 52.81 & 71.37 & 88.31 & 69.32 & 99.47 & 60.0 \\
$+$ \textbf{SLA} & \textbf{53.88} & \textbf{71.55} & \textbf{88.67} & \textbf{70.19} & \textbf{100.44} & \textbf{60.0} \\
\bottomrule
\end{tabular}%
}
\end{table}

As shown in Table~\ref{tab:supp_routing_pruning}, SLA gives the strongest overall performance under the shared-router protocol. It achieves the highest scores on MME-RW, OK-VQA, TextVQA, and VizWiz, and improves the average relative performance to 100.44 with a 60.0\% final Slow-path visual-token budget. Other methods at the same retention ratio reach at most 99.47 average relative performance. Because all pruning variants use the same zero-shot outputs, Fast/Slow assignments, and Slow-path sampling protocol, this comparison controls for the context-allocation concern raised for the main comparison. The results show that SLA remains effective even when competing pruning methods are evaluated under the same routed-context setting.

We agree that the largest absolute latency reduction comes from sample-level routing, which is expected because it skips entire M-ICL calls for easy samples. However, routing alone cannot accelerate samples that genuinely require demonstrations. Layer-adaptive pruning addresses this complementary regime: under the same routed slow-path set and the same token budget, it consistently outperforms uniform and existing pruning strategies, showing that the layer-adaptive design is necessary for preserving accuracy while reducing the remaining M-ICL cost.

Routing provides the major sample-level acceleration by bypassing unnecessary M-ICL calls, while layer-adaptive pruning further reduces the cost of the remaining hard samples. The goal of pruning is not to produce large accuracy gains, but to improve the efficiency-performance Pareto frontier under the slow-path budget.

\section{Framework Implementation and Visualization}

\subsection{Uncertainty and Demonstration Utility}

To further examine the routing mechanism of SLA, we conduct additional experiments on the relationship between zero-shot uncertainty and demonstration utility. The results show that predictive entropy not only reflects zero-shot query difficulty, but also identifies samples that are more likely to benefit from 4-shot in-context demonstrations. This supports its use as an effective signal for routing uncertain samples to the Slow path.

For each evaluation sample $i$, let $s_i^{\mathrm{ZS}}$ and $s_i^{\mathrm{ICL}}$ denote the task-specific scores obtained by zero-shot inference and 4-shot M-ICL, respectively. We define the sample-level ICL gain and its binary routing target as
\begin{equation}
\Delta_i = s_i^{\mathrm{ICL}} - s_i^{\mathrm{ZS}},
\qquad
b_i = \mathbb{1}[\Delta_i > 0],
\label{eq:supp_icl_gain}
\end{equation}
where $b_i=1$ indicates that the sample benefits from demonstrations. Ties with $\Delta_i=0$ are treated as non-beneficial. We evaluate Qwen3-VL-8B-Instruct on 15,000 samples from OK-VQA, TextVQA, and VizWiz. Four-shot demonstration sampling is repeated over multiple random seeds, with deterministic selection within each seed, and the reported results are averaged across seeds. Zero-shot and 4-shot inference otherwise share the same decoding configuration.

We evaluate two complementary properties of the router. First, we treat $U_i$ as a continuous score for predicting $b_i$ and report AUROC and AUPRC. The macro random baselines are 0.500 AUROC and 0.228 AUPRC. Second, we evaluate the main-results predictive-entropy threshold $\tau=0.015$, which yields a 43\% Slow-path rate on this evaluation pool. For comparison, maximum token probability, probability margin, and energy are computed from the same zero-shot pre-pass and oriented so that larger values indicate greater uncertainty.

At the operating threshold, let $r_i=\mathbb{1}[U_i\geq\tau]$ denote the Slow-path decision. We report the Slow-path rate and the false-fast rate (FFR):
\begin{equation}
\begin{aligned}
\mathrm{SlowRate}&=\frac{1}{n}\sum_i r_i, &
\mathrm{FFR}&=\frac{\sum_i(1-r_i)b_i}{\sum_i b_i}.
\end{aligned}
\label{eq:supp_routing_metrics}
\end{equation}
FFR measures the fraction of ICL-beneficial samples routed to the zero-shot path. We also report Slow-path precision, recall, and the unhelpful-slow rate (USR), i.e., the fraction of Slow-path samples with non-positive ICL gain.

Table~\ref{tab:supp_routing_quadrants} shows the operating behavior of the uncertainty router. Of the 15,000 samples, 3,422 (22.81\%) have positive sample-level ICL gain. SLA assigns 8,550 samples (57.0\%) to the Fast path, including 7,708 samples (51.39\% of the full evaluation pool) that have no positive ICL gain. The Slow path is therefore not an oracle set of ICL-beneficial examples; rather, it is a compute budget selected by zero-shot uncertainty. Within this 43.0\% budget, 40.00\% of routed samples have positive ICL gain, compared with the 22.81\% base rate, while 60.00\% remain unhelpful for 4-shot demonstrations.

\begin{table}[t]
\centering
\caption{Four-way analysis of predictive-entropy routing on Qwen3-VL-8B, pooled over OK-VQA, TextVQA, and VizWiz. Each entry reports the percentage of all 15,000 evaluation samples in the corresponding group.}
\label{tab:supp_routing_quadrants}
\setlength{\tabcolsep}{4pt}
\scriptsize
\resizebox{\columnwidth}{!}{%
\begin{tabular}{lcc}
\toprule
& $\Delta_i\leq 0$ & $\Delta_i>0$ \\
\midrule
Low uncertainty ($U_i<\tau$) & 51.39 (correct Fast) & 5.61 (false Fast) \\
High uncertainty ($U_i\geq\tau$) & 25.80 (unhelpful Slow) & 17.20 (correct Slow) \\
\bottomrule
\end{tabular}
}
\end{table}

\begin{table}[t]
\centering
\caption{Ability of zero-shot confidence signals to predict positive sample-level ICL gain over 15,000 samples. Each entry reports AUROC/AUPRC. Predictive entropy obtains macro AUROC/AUPRC of 0.720/0.400.}
\label{tab:supp_icl_gain_detection}
\setlength{\tabcolsep}{2pt}
\scriptsize
\resizebox{\columnwidth}{!}{%
\begin{tabular}{lcccc}
\toprule
\textbf{Routing signal} & \textbf{OK-VQA} & \textbf{TextVQA} & \textbf{VizWiz} & \textbf{Macro} \\
\midrule
Maximum probability & 0.660/0.350 & 0.640/0.310 & 0.680/0.360 & 0.660/0.340 \\
Probability margin & 0.690/0.380 & 0.670/0.340 & 0.700/0.380 & 0.687/0.367 \\
Energy & 0.700/0.390 & 0.680/0.350 & 0.710/0.390 & 0.697/0.377 \\
\textbf{Predictive entropy (SLA)} & \textbf{0.730/0.430} & \textbf{0.700/0.370} & \textbf{0.730/0.400} & \textbf{0.720/0.400} \\
Random baseline & 0.500/0.255 & 0.500/0.183 & 0.500/0.246 & 0.500/0.228 \\
\bottomrule
\end{tabular}%
}
\end{table}

Table~\ref{tab:supp_icl_gain_detection} evaluates each signal as a ranking score for positive ICL gain. Predictive entropy obtains the strongest AUROC/AUPRC on all three datasets and the best macro result, 0.720/0.400. We therefore use predictive entropy as the default SLA routing signal while recognizing that its ranking remains imperfect.

Table~\ref{tab:supp_routing_operating_point} compares predictive-entropy routing with random and oracle allocation under the same 43.0\% Slow-path budget. Entropy routing recovers 75.39\% of ICL-beneficial samples with 40.00\% precision, reducing the false-fast rate from 57.00\% under random routing to 24.61\% and the unhelpful-slow rate from 77.19\% to 60.00\%. The matched-budget oracle reaches 100.00\% recall and zero false-fast errors, but its 46.95\% unhelpful-slow rate is nonzero because the 43.0\% Slow-path budget exceeds the 22.81\% positive prevalence. Thus, predictive entropy substantially enriches the Slow path relative to random allocation, while the remaining gap to the oracle leaves room for improved routing.

\begin{table}[!t]
\centering
\caption{Routing quality on 15,000 samples under a matched 43.0\% Slow-path budget. Predictive entropy uses the frozen Qwen3-VL threshold $\tau=0.015$. Random routing selects the same expected fraction of samples, while the oracle prioritizes all positive-gain samples and fills the remaining Slow-path budget with non-positive samples.}
\label{tab:supp_routing_operating_point}
\setlength{\tabcolsep}{2.5pt}
\scriptsize
\resizebox{\columnwidth}{!}{%
\begin{tabular}{lccc}
\toprule
\textbf{Metric} & \textbf{Entropy routing} & \textbf{Random @ 43\% Slow} & \textbf{Oracle @ 43\% Slow} \\
\midrule
Precision & \textbf{40.00\%} & 22.81\% & 53.05\% \\
Recall & \textbf{75.39\%} & 43.00\% & 100.00\% \\
False-fast rate & \textbf{24.61\%} & 57.00\% & 0.00\% \\
Unhelpful-slow rate & \textbf{60.00\%} & 77.19\% & 46.95\% \\
Slow rate & 43.00\% & 43.00\% & 43.00\% \\
\bottomrule
\end{tabular}%
}
\end{table}

\subsection{Failure-Case Analysis}
\label{sec:supp_failure_analysis}

We analyze three failure modes. \emph{False-fast} samples satisfy $U_i<\tau$ and $\Delta_i>0$, meaning that SLA returns the zero-shot prediction although 4-shot M-ICL would improve the answer. \emph{Unhelpful-slow} samples satisfy $U_i\geq\tau$ and $\Delta_i\leq0$, meaning that the selected demonstrations provide no positive gain despite Slow-path computation. \emph{Pruning-regression} samples are routed to the Slow path but score lower after SLA pruning than under unpruned 4-shot M-ICL.

\begin{figure*}[!t]
    \centering
    \includegraphics[width=\textwidth]{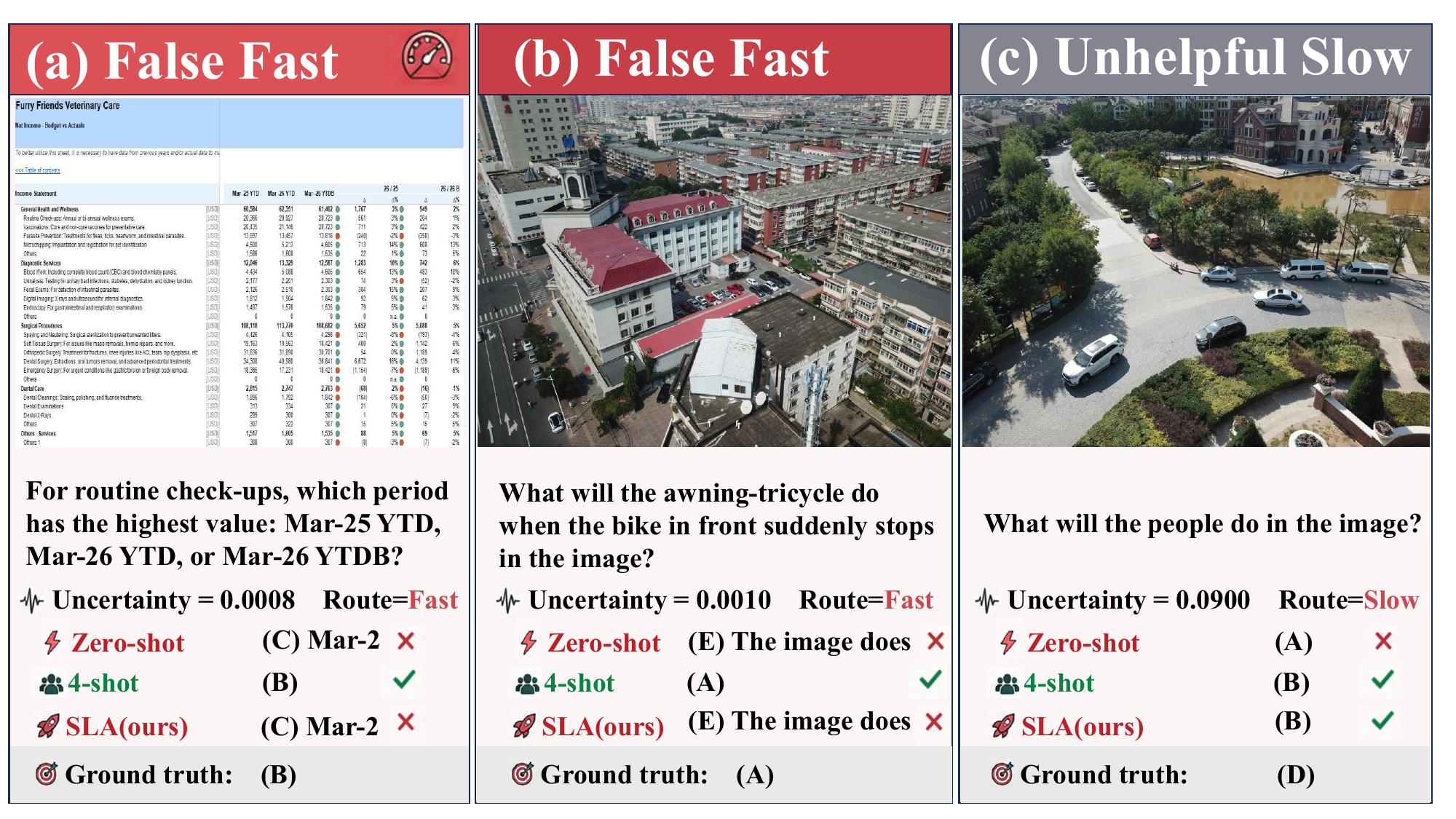}
    \caption{Representative routing failure cases. Fig.~\ref{fig:supp_failure_cases}(a) and Fig.~\ref{fig:supp_failure_cases}(b) are false-fast cases: low-uncertainty queries are assigned to the Fast path even though the 4-shot prediction matches the ground truth. Fig.~\ref{fig:supp_failure_cases}(c) is an unhelpful-slow case: the query is assigned to the Slow path, but the selected 4-shot context does not correct the prediction. Each case reports uncertainty $U$, routing decision, zero-shot prediction, 4-shot prediction, SLA output, and ground truth.}
    \label{fig:supp_failure_cases}
\end{figure*}

As shown in Fig.~\ref{fig:supp_failure_cases}(a) and Fig.~\ref{fig:supp_failure_cases}(b), false-fast errors occur when predictive entropy is low but demonstrations would correct the prediction. Fig.~\ref{fig:supp_failure_cases}(c) shows an unhelpful-slow case, where the selected context does not improve the answer. These examples illustrate the practical boundaries of uncertainty-based routing and demonstration selection.

We then quantify the prevalence of these failure modes in Table~\ref{tab:supp_failure_summary}. Let $s_i^{\mathrm{SLA}}$ denote the score produced by the complete SLA framework. In addition to FFR in Eq.~\eqref{eq:supp_routing_metrics}, we report
\begin{equation}
\begin{aligned}
\mathrm{USR}
&=\frac{\sum_i r_i\mathbb{1}[\Delta_i\leq0]}
{\sum_i r_i},\\
\mathrm{PRR}
&=\frac{\sum_i r_i\mathbb{1}[s_i^{\mathrm{SLA}}<s_i^{\mathrm{ICL}}]}
{\sum_i r_i},
\end{aligned}
\label{eq:supp_failure_rates}
\end{equation}
where USR is the unhelpful-slow rate and PRR is the pruning-regression rate among Slow-path samples. For MME-RealWorld, TextVQA, and VizWiz, we use the corresponding per-sample benchmark score.

\begin{table}[t]
\centering
\caption{Summary of SLA failure modes on MME-RealWorld, TextVQA, and VizWiz. FFR measures ICL-beneficial samples incorrectly assigned to the Fast path, USR measures Slow-path samples with non-positive ICL gain, and PRR measures Slow-path samples whose score decreases after pruning relative to unpruned 4-shot M-ICL.}
\label{tab:supp_failure_summary}
\setlength{\tabcolsep}{5pt}
\small
\begin{tabular}{lccc}
\toprule
\textbf{Dataset} & \textbf{FFR}$\downarrow$ & \textbf{USR}$\downarrow$ & \textbf{PRR}$\downarrow$ \\
\midrule
MME-RealWorld & 21.98\% & 76.38\% & 0.00\% \\
TextVQA & 30.80\% & 66.53\% & 0.00\% \\
VizWiz & 28.00\% & 74.81\% & 0.14\% \\
\midrule
\textbf{Macro average} & 26.93\% & 72.57\% & \textbf{0.05\%} \\
\bottomrule
\end{tabular}
\end{table}

Table~\ref{tab:supp_failure_summary} further quantifies the failure modes illustrated above. The FFR values show that a single zero-shot uncertainty signal misses a nontrivial fraction of samples that benefit from demonstrations. The USR values show the complementary limitation: many Slow-path samples do not receive positive gain from the selected demonstrations. In contrast, the macro PRR is only $0.05\%$, indicating that visual-token pruning rarely introduces additional regression once a query enters the Slow path. Thus, the main limitation is sample-level routing and demonstration utility, rather than the pruning module itself.

\subsection{Token Pruning Visualization}

\begin{figure*}[!t]
\centering
\includegraphics[width=\textwidth]{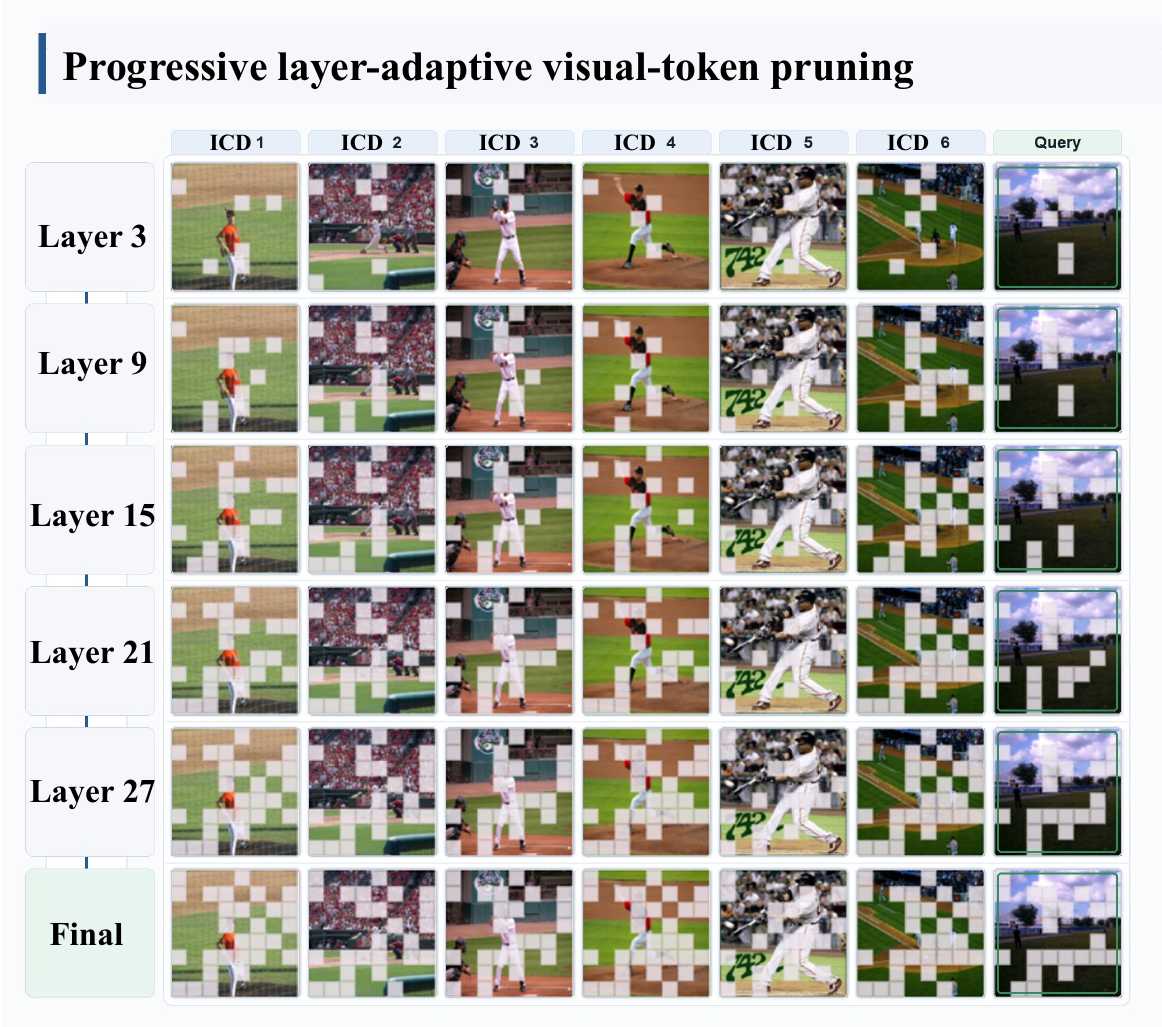}
\caption{Representative visual-token pruning trajectory per cross-attention layer under the 6-shot setting with target final token ratio $r=0.60$. The non-uniform reductions reflect layer-adaptive allocation of the pruning budget.}
\label{fig:supp_pruning_slots}
\end{figure*}

Figure~\ref{fig:supp_pruning_slots} visualizes a representative visual-token pruning trajectory. The amount of visual-token pruning at each layer is determined by the layer-wise redundancy score rather than a uniform per-layer ratio. SLA assigns more pruning to layers with concentrated importance distributions while preserving the target final token ratio $r$. This 6-shot example is used only to provide a visually compact trajectory with multiple demonstrations, whereas the primary quantitative pruning experiments use the 4-shot setting specified in the main paper.

\begin{algorithm}[t]
\caption{SLA: Sample- and Layer-Adaptive Acceleration}
\label{alg:supp_sla}
\footnotesize
\noindent\textit{Overview.} SLA first routes low-uncertainty queries to the Fast path. High-uncertainty queries enter the Slow path, where demonstrations are retrieved and visual tokens are progressively pruned using layer-wise redundancy before decoding.
\par\smallskip
\begin{algorithmic}[1]
\REQUIRE Model $\mathcal{M}$, query $(\hat{I},\hat{Q})$, ICD pool $\mathcal{P}$, thresholds $\tau,r$, pruning parameters $T_s,\mu,\gamma$
\ENSURE Prediction $\hat{y}$
\STATE Run a zero-shot forward pass and collect token distributions $\{p_t\}$.
\STATE Compute normalized entropy $U(\hat{Q})$ over valid generated tokens.
\IF{$U(\hat{Q}) < \tau$}
    \STATE Return the zero-shot prediction.
\ENDIF
\STATE Retrieve $N$ in-context demonstrations from $\mathcal{P}$.
\STATE Initialize visual token mask $\mathbf{m}^{(0)}=\mathbf{1}$, cumulative token ratio $R_0=1$, and pruning-layer index $t=0$.
\FOR{each layer $\ell$}
    \IF{$\ell$ is an intermediate pruning layer}
        \STATE $t\gets t+1$.
        \STATE Compute query-visual importance scores $s_j^{(\ell)}$.
        \STATE Compute the score distribution $p_j^{(t)}$ and redundancy $D_t$.
        \STATE Allocate the remaining budget to obtain $\rho_t$.
        \STATE Keep the top $k_t$ active tokens and update $\mathbf{m}^{(\ell)}$ and $R_t$.
    \ELSE
        \STATE Preserve the previous mask $\mathbf{m}^{(\ell)}=\mathbf{m}^{(\ell-1)}$.
    \ENDIF
\ENDFOR
\STATE Decode and return $\hat{y}$.
\end{algorithmic}
\end{algorithm}

\section{Implementation Details}

\subsection{Uncertainty Estimation}

At each decoding step $t$, we compute the normalized Shannon entropy over the vocabulary $\mathcal{V}$:
\begin{equation}
e_t = -\frac{1}{\log |\mathcal{V}|}\sum_{v=1}^{|\mathcal{V}|}p_t(v)\log p_t(v),
\quad e_t \in [0,1].
\end{equation}
To reduce noise from punctuation, whitespace, and model-specific special tokens, we compute the uncertainty score only over the valid generated tokens $\mathcal{T}_{\mathrm{valid}}$:
\begin{equation}
U(\hat{Q}) = \frac{1}{|\mathcal{T}_{\mathrm{valid}}|}\sum_{t\in \mathcal{T}_{\mathrm{valid}}} e_t .
\end{equation}
For most VQA queries, the number of valid tokens is small, making this estimate efficient and stable. In the OpenFlamingo-9B setting, the zero-shot routing pre-pass costs only $0.12$G Attention-FLOPs, which is $3.1\%$ of the standard 4-shot attention cost ($3.82$G). Therefore, the additional routing cost for difficult samples is small, and the relative computation saving becomes more pronounced as the context length increases.

\subsection{Dynamic Token Pruning}

We partition model layers into three functional groups. Early layers act as probe layers, where the complete visual-token sequence is preserved to establish initial visual grounding. Intermediate layers serve as pruning layers, where redundant visual tokens are progressively removed. After the final pruning layer, no additional tokens are discarded, and late layers operate on the fixed post-pruning subset produced by the intermediate layers.

At an intermediate layer $\ell$, the importance of visual slot $j$ is computed using query-key similarity:
\begin{equation}
s_j^{(\ell)} =
\frac{1}{|\mathcal{H}|T_q}
\sum_{h\in\mathcal{H}}\sum_{i\in\mathcal{Q}}
\cos\left(\mathbf{q}_{i}^{(\ell,h)},\mathbf{k}_{j}^{(\ell,h)}\right),
\end{equation}
where $\mathcal{Q}$ indexes the last $T_q=30$ query tokens. This score measures how strongly each visual token is related to the current textual context.

Let $\mathcal{L}_p=(\ell_1,\ldots,\ell_n)$ denote the ordered pruning layers and $\mathcal{V}_t$ the active visual tokens before the $t$-th pruning layer. We first normalize the current semantic scores and compute a layer-wise redundancy score:
\begin{equation}
\begin{aligned}
p_j^{(t)}
&=\frac{\exp(s_j^{(\ell_t)}/T_s)}
{\sum_{u\in\mathcal{V}_t}\exp(s_u^{(\ell_t)}/T_s)},\\
D_t
&=1+\frac{\sum_{j\in\mathcal{V}_t}p_j^{(t)}\log p_j^{(t)}}
{\log|\mathcal{V}_t|}.
\end{aligned}
\end{equation}
Here, a larger $D_t$ indicates a more concentrated importance distribution and permits stronger pruning.

The adaptive layer-wise ratio for the $t$-th pruning layer is
\begin{equation}
\alpha_t=\frac{\exp[\gamma(D_t-\mu)]}
{\exp[\gamma(D_t-\mu)]+n-t},
\qquad
\rho_t=\left(\frac{r}{R_{t-1}}\right)^{\alpha_t}.
\end{equation}
SLA prunes to $k_t=\lceil|\mathcal{V}_t|\rho_t\rceil$ active tokens and updates $R_t=R_{t-1}\rho_t$, with $R_0=1$. Since $\alpha_n=1$, the final pruning layer satisfies $R_n=r$ before integer rounding. Thus, both the active token identities and the pruning ratios vary across layers while respecting the same final token budget. The complete SLA inference procedure is summarized in Algorithm~\ref{alg:supp_sla}, including uncertainty-based routing, Slow-path demonstration selection, layer-adaptive visual-token pruning, and final decoding.

\subsection{Complexity Analysis}

SLA reduces computation through a dual-level adaptive mechanism that combines sample-level routing and layer-wise token pruning. Let $\alpha$ denote the fraction of queries routed to the zero-shot Fast path, $C_0$ the routing pre-pass cost incurred by every query, and $C_{\mathrm{pruned}}$ the additional pruned M-ICL cost incurred by a Slow-path query. The expected per-sample Attention-FLOPs are
\begin{equation}
\mathbb{E}[C_{\mathrm{SLA}}] =
C_0 + (1-\alpha)C_{\mathrm{pruned}},
\end{equation}
where $C_0 \approx 0.12$G and the unpruned 4-shot M-ICL cost is $C_N \approx 3.82$G under the same attention-operation accounting protocol. The overall acceleration arises from two complementary sources. Sample routing eliminates the complete M-ICL computation for Fast-path queries, whereas dynamic pruning reduces visual-token computation for the remaining Slow-path queries. Therefore, the reported end-to-end FLOPs and latency should be interpreted as the combined benefit of both components rather than the effect of token pruning alone.

\subsection{Quantitative Analysis of Layer-Wise Visual Redundancy}
\label{sec:supp_layer_quant}

In addition to the qualitative visualization in the main paper, we conduct two quantitative analyses of layer-wise visual redundancy. The first analysis measures the layer-wise gated cross-attention residual contribution, while the second evaluates pruning sensitivity over different layer groups. Together, these experiments quantify where visual information is most concentrated across depth and validate the design choice of applying visual-token pruning mainly in intermediate layers.

\noindent \textbf{Layer-wise gated cross-attention contribution.}
We measure the relative magnitude of the gated cross-attention residual at the cross-attention block contained in each diagnostic window:
\begin{equation}
c_\ell = \frac{1}{|\mathcal{Q}|}
\sum_{i\in\mathcal{Q}}
\frac{\left\|\tanh(g_\ell)\,\mathrm{CA}_\ell
(\mathbf{h}^{(\ell)}_i,\mathbf{V})\right\|_2}
{\left\|\mathbf{h}^{(\ell)}_i\right\|_2+\epsilon},
\end{equation}
where $g_\ell$ is the learned cross-attention gate and $\mathcal{Q}$ contains the last 30 query-side prompt tokens. We use the cross-attention blocks in three architecture-aligned four-layer windows: shallow L1--L4, middle L13--L16, and deep L29--L32. Their contributions are normalized as
\begin{equation}
\tilde{c}_\ell = \frac{c_\ell}{c_{4}+c_{16}+c_{32}}.
\end{equation}
We use OpenFlamingo-9B in the 4-shot setting and the full evaluation split of each dataset. Demonstration sampling is repeated over multiple random seeds, with deterministic selection within each seed, and the reported results are averaged across seeds for consistency with the other controlled ablations. For MME-RealWorld, which has no separate demonstration split, demonstrations are sampled from the evaluation pool after excluding the query. Table~\ref{tab:supp_attention_mass} shows a strongly depth-dependent contribution pattern: the shallow window accounts for $77.08\%$ on average, whereas the middle and deep windows account for $15.70\%$ and $7.22\%$, respectively. Thus, nearly $80\%$ of the normalized residual contribution is concentrated in the shallow window, confirming its primary role in visual grounding. The lower residual magnitude in the deep window should not be interpreted as a motivation for late pruning, because these layers are immediately upstream of the final prediction and operate on post-pruning visual evidence for semantic aggregation and output generation. Moreover, pruning in deep layers provides limited additional computation saving because only a small number of layers remain afterward.

\begin{table}[!t]
\centering
\caption{Normalized gated cross-attention residual contribution (\%) at three architecture-aligned layer windows of OpenFlamingo-9B in the 4-shot setting. Shallow+Deep is the sum of the two boundary-window contributions.}
\label{tab:supp_attention_mass}
\setlength{\tabcolsep}{4pt}
\small
\begin{tabular}{lcccc}
\toprule
\textbf{Dataset} & \textbf{Shallow} & \textbf{Middle} & \textbf{Deep} & \textbf{Shallow+Deep} \\
\midrule
MME-RealWorld & 73.76 & 13.70 & 12.54 & 86.30 \\
TextVQA & 78.61 & 16.81 & 4.59 & 83.19 \\
OK-VQA & 78.86 & 16.59 & 4.55 & 83.41 \\
\midrule
Average & 77.08 & 15.70 & 7.22 & 84.30 \\
\bottomrule
\end{tabular}
\end{table}

\noindent \textbf{Layer-group pruning sensitivity.}
Cross-attention contribution is an informative proxy, but it does not by itself establish the causal contribution of visual tokens to model predictions. We therefore conduct a matched-budget layer-wise pruning intervention using OpenFlamingo-9B under the 4-shot setting. The same evaluation samples are used for all variants, and demonstration sampling is repeated over multiple random seeds. For every seed and query, all variants use exactly the same demonstration identities and order, and the reported results are averaged across seeds. Uncertainty-guided routing is disabled so that every sample follows the M-ICL path. For MME-RealWorld, demonstrations are sampled from the evaluation pool after excluding the query because the benchmark provides no separate demonstration split. We compare three equal-length pruning windows: shallow layers L1--L4, middle layers L13--L16, and deep layers L29--L32. Each window uses the same final token ratio $r=0.60$ and the same semantic-similarity pruning criterion. This diagnostic experiment prunes only within the selected window, whereas SLA inference keeps pruned tokens inactive in subsequent layers.

We evaluate the resulting performance on MME-RealWorld, OK-VQA, and TextVQA and report the performance drop relative to the unpruned model, averaged across the three datasets. The shallow, middle, and deep windows yield average drops of $0.24$, $0.09$, and $0.21$ points, respectively. The middle window is therefore the least sensitive to matched-budget pruning, whereas the larger degradation in the deep window suggests that altering visual evidence close to the output can interfere with final semantic aggregation and output stability.

\begin{table}[!t]
\centering
\caption{Matched-budget layer-wise pruning intervention on OpenFlamingo-9B under the 4-shot setting. Each window contains four language-model layers and one cross-attention block and uses the same final token ratio $r=0.60$. Avg. Drop is the performance decrease relative to the unpruned model, averaged across MME-RealWorld, OK-VQA, and TextVQA.}
\label{tab:supp_pruning_sensitivity}
\setlength{\tabcolsep}{6pt}
\small
\begin{tabular}{lc}
\toprule
\textbf{Pruning Window} & \textbf{Avg. Drop}$\downarrow$ \\
\midrule
No pruning & 0.00 \\
Shallow L1--L4 & 0.24 \\
Middle L13--L16 & \textbf{0.09} \\
Deep L29--L32 & 0.21 \\
\bottomrule
\end{tabular}
\end{table}

Together, these analyses move beyond a purely qualitative interpretation of attention. The residual-contribution statistics reveal that visual grounding is concentrated in the shallow window, while the matched-budget intervention identifies the middle window as the least sensitive to token removal. Deep-window pruning produces a larger drop than middle-window pruning and offers limited additional savings because few layers remain. The evidence therefore supports a layer-wise policy that preserves all visual tokens during early grounding, progressively prunes them in intermediate layers, and freezes the post-pruning subset before final semantic aggregation and prediction.

\section{Limitations}

Although SLA improves the accuracy--efficiency trade-off across the evaluated models and benchmarks, it has several limitations. First, SLA is training-free but not calibration-free: its routing and pruning hyperparameters may require lightweight calibration when transferred to a new model family, architecture, or domain. As discussed in Sec.~\ref{sec:supp_threshold_calibration}, a calibrated threshold transfers across datasets within a model family, but we do not claim that the same numerical threshold transfers without calibration across model families. Second, predictive entropy cannot eliminate all overconfident zero-shot errors, as quantified by the false-fast analysis in Sec.~\ref{sec:supp_failure_analysis}. Third, token-concatenation architectures require model-specific identification and masking of visual-token positions. Future work will explore more adaptive calibration strategies and broader architecture-aware implementations.

\FloatBarrier


\begin{thebibliography}{51}
\providecommand{\natexlab}[1]{#1}

\bibitem[{Aky{\"u}rek et~al.(2024)Aky{\"u}rek, Wang, Kim, and
  Andreas}]{ICL_survey2}
Aky{\"u}rek, E.; Wang, B.; Kim, Y.; and Andreas, J. 2024.
\newblock In-context language learning: Architectures and algorithms.
\newblock \emph{arXiv preprint arXiv:2401.12973}.

\bibitem[{Alayrac et~al.(2022)Alayrac, Donahue, Luc, Miech, Barr, Hasson, Lenc,
  Mensch, Millican, Reynolds et~al.}]{M_ICL_survey2}
Alayrac, J.-B.; Donahue, J.; Luc, P.; Miech, A.; Barr, I.; Hasson, Y.; Lenc,
  K.; Mensch, A.; Millican, K.; Reynolds, M.; et~al. 2022.
\newblock Flamingo: a visual language model for few-shot learning.
\newblock \emph{Advances in neural information processing systems}, 35:
  23716--23736.

\bibitem[{Alvar et~al.(2025)Alvar, Singh, Akbari, and
  Zhang}]{Divprune_diversity}
Alvar, S.~R.; Singh, G.; Akbari, M.; and Zhang, Y. 2025.
\newblock Divprune: Diversity-based visual token pruning for large multimodal
  models.
\newblock In \emph{Proceedings of the Computer Vision and Pattern Recognition
  Conference}, 9392--9401.

\bibitem[{Antol et~al.(2015)Antol, Agrawal, Lu, Mitchell, Batra, Zitnick, and
  Parikh}]{vqa2v}
Antol, S.; Agrawal, A.; Lu, J.; Mitchell, M.; Batra, D.; Zitnick, C.~L.; and
  Parikh, D. 2015.
\newblock Vqa: Visual question answering.
\newblock In \emph{Proceedings of the IEEE international conference on computer
  vision}, 2425--2433.

\bibitem[{Arif et~al.(2025)Arif, Yoon, Nikolopoulos, Vandierendonck, John, and
  Ji}]{Hired_attention_based}
Arif, K. H.~I.; Yoon, J.; Nikolopoulos, D.~S.; Vandierendonck, H.; John, D.;
  and Ji, B. 2025.
\newblock Hired: Attention-guided token dropping for efficient inference of
  high-resolution vision-language models.
\newblock In \emph{Proceedings of the AAAI Conference on Artificial
  Intelligence}, volume~39, 1773--1781.

\bibitem[{Awadalla et~al.(2023)Awadalla, Gao, Gardner, Hessel, Hanafy, Zhu,
  Marathe, Bitton, Gadre, Sagawa et~al.}]{openflamingo}
Awadalla, A.; Gao, I.; Gardner, J.; Hessel, J.; Hanafy, Y.; Zhu, W.; Marathe,
  K.; Bitton, Y.; Gadre, S.; Sagawa, S.; et~al. 2023.
\newblock Openflamingo: An open-source framework for training large
  autoregressive vision-language models.
\newblock \emph{arXiv preprint arXiv:2308.01390}.

\bibitem[{Bai et~al.(2025)Bai, Cai, Chen, Chen, Chen, Cheng, Deng, Ding, Gao,
  Ge et~al.}]{qwen3}
Bai, S.; Cai, Y.; Chen, R.; Chen, K.; Chen, X.; Cheng, Z.; Deng, L.; Ding, W.;
  Gao, C.; Ge, C.; et~al. 2025.
\newblock Qwen3-vl technical report.
\newblock \emph{arXiv preprint arXiv:2511.21631}.

\bibitem[{Basu et~al.(2024)Basu, Grayson, Morrison, Nushi, Feizi, and
  Massiceti}]{visual_process_2}
Basu, S.; Grayson, M.; Morrison, C.; Nushi, B.; Feizi, S.; and Massiceti, D.
  2024.
\newblock Understanding information storage and transfer in multi-modal large
  language models.
\newblock \emph{Advances in Neural Information Processing Systems}, 37:
  7400--7426.

\bibitem[{Bigham et~al.(2010)Bigham, Jayant, Ji, Little, Miller, Miller,
  Miller, Tatarowicz, White, White et~al.}]{vizwiz}
Bigham, J.~P.; Jayant, C.; Ji, H.; Little, G.; Miller, A.; Miller, R.~C.;
  Miller, R.; Tatarowicz, A.; White, B.; White, S.; et~al. 2010.
\newblock Vizwiz: nearly real-time answers to visual questions.
\newblock In \emph{Proceedings of the 23nd annual ACM symposium on User
  interface software and technology}, 333--342.

\bibitem[{Bonnefon and Rahwan(2020)}]{human_think_fast_slow2}
Bonnefon, J.-F.; and Rahwan, I. 2020.
\newblock Machine thinking, fast and slow.
\newblock \emph{Trends in Cognitive Sciences}, 24(12): 1019--1027.

\bibitem[{Booch et~al.(2021)Booch, Fabiano, Horesh, Kate, Lenchner, Linck,
  Loreggia, Murgesan, Mattei, Rossi et~al.}]{human_think_fast_slow3}
Booch, G.; Fabiano, F.; Horesh, L.; Kate, K.; Lenchner, J.; Linck, N.;
  Loreggia, A.; Murgesan, K.; Mattei, N.; Rossi, F.; et~al. 2021.
\newblock Thinking fast and slow in AI.
\newblock In \emph{Proceedings of the AAAI Conference on Artificial
  Intelligence}, volume~35, 15042--15046.

\bibitem[{Bordes et~al.(2024)Bordes, Pang, Ajay, Li, Bardes, Petryk, Ma{\~n}as,
  Lin, Mahmoud, Jayaraman et~al.}]{multimodal_survey3}
Bordes, F.; Pang, R.~Y.; Ajay, A.; Li, A.~C.; Bardes, A.; Petryk, S.;
  Ma{\~n}as, O.; Lin, Z.; Mahmoud, A.; Jayaraman, B.; et~al. 2024.
\newblock An introduction to vision-language modeling.
\newblock \emph{arXiv preprint arXiv:2405.17247}.

\bibitem[{Cai et~al.(2024)Cai, Yang, Gao, and Lee}]{M3}
Cai, M.; Yang, J.; Gao, J.; and Lee, Y.~J. 2024.
\newblock Matryoshka multimodal models.
\newblock \emph{arXiv preprint arXiv:2405.17430}.

\bibitem[{Chen et~al.(2024{\natexlab{a}})Chen, Li, Dong, Zhang, Zang, Chen,
  Duan, Wang, Qiao, Lin et~al.}]{MMstar}
Chen, L.; Li, J.; Dong, X.; Zhang, P.; Zang, Y.; Chen, Z.; Duan, H.; Wang, J.;
  Qiao, Y.; Lin, D.; et~al. 2024{\natexlab{a}}.
\newblock Are we on the right way for evaluating large vision-language models?
\newblock \emph{Advances in Neural Information Processing Systems}, 37:
  27056--27087.

\bibitem[{Chen et~al.(2024{\natexlab{b}})Chen, Zhao, Liu, Bai, Lin, Zhou, and
  Chang}]{fastv}
Chen, L.; Zhao, H.; Liu, T.; Bai, S.; Lin, J.; Zhou, C.; and Chang, B.
  2024{\natexlab{b}}.
\newblock An image is worth 1/2 tokens after layer 2: Plug-and-play inference
  acceleration for large vision-language models.
\newblock In \emph{European Conference on Computer Vision}, 19--35. Springer.

\bibitem[{Chen et~al.(2024{\natexlab{c}})Chen, Xiong, Liu, Wu, Xiao, Gao, and
  He}]{chen2024context}
Chen, S.; Xiong, M.; Liu, J.; Wu, Z.; Xiao, T.; Gao, S.; and He, J.
  2024{\natexlab{c}}.
\newblock In-context sharpness as alerts: an inner representation perspective
  for hallucination mitigation.
\newblock In \emph{Proceedings of the 41st International Conference on Machine
  Learning}, 7553--7567.

\bibitem[{Chen et~al.(2015)Chen, Fang, Lin, Vedantam, Gupta, Doll{\'a}r, and
  Zitnick}]{coco}
Chen, X.; Fang, H.; Lin, T.-Y.; Vedantam, R.; Gupta, S.; Doll{\'a}r, P.; and
  Zitnick, C.~L. 2015.
\newblock Microsoft coco captions: Data collection and evaluation server.
\newblock \emph{arXiv preprint arXiv:1504.00325}.

\bibitem[{Cohen(1960)}]{Cohen}
Cohen, J. 1960.
\newblock A coefficient of agreement for nominal scales.
\newblock \emph{Educational and psychological measurement}, 20(1): 37--46.

\bibitem[{Dong et~al.(2024)Dong, Li, Dai, Zheng, Ma, Li, Xia, Xu, Wu, Chang
  et~al.}]{ICL_survey1}
Dong, Q.; Li, L.; Dai, D.; Zheng, C.; Ma, J.; Li, R.; Xia, H.; Xu, J.; Wu, Z.;
  Chang, B.; et~al. 2024.
\newblock A survey on in-context learning.
\newblock In \emph{Proceedings of the 2024 conference on empirical methods in
  natural language processing}, 1107--1128.

\bibitem[{Gao et~al.(2025)Gao, Qiao, Wu, Wang, Cao, and Li}]{gao2025aim}
Gao, J.; Qiao, Q.; Wu, T.; Wang, Z.; Cao, Z.; and Li, W. 2025.
\newblock Aim: Let any multimodal large language models embrace efficient
  in-context learning.
\newblock In \emph{Proceedings of the AAAI Conference on Artificial
  Intelligence}, volume~39, 3077--3085.

\bibitem[{Hendrycks and Gimpel(2016)}]{Max_Probability}
Hendrycks, D.; and Gimpel, K. 2016.
\newblock A baseline for detecting misclassified and out-of-distribution
  examples in neural networks.
\newblock \emph{arXiv preprint arXiv:1610.02136}.

\bibitem[{Huang et~al.(2025)Huang, Zou, Wang, Xi, Xie, and Wang}]{kvcache1}
Huang, K.; Zou, H.; Wang, B.; Xi, Y.; Xie, Z.; and Wang, H. 2025.
\newblock AirCache: Activating Inter-modal Relevancy KV Cache Compression for
  Efficient Large Vision-Language Model Inference.
\newblock In \emph{Proceedings of the IEEE/CVF International Conference on
  Computer Vision}, 23958--23967.

\bibitem[{Hudson and Manning(2019)}]{GQA}
Hudson, D.~A.; and Manning, C.~D. 2019.
\newblock Gqa: A new dataset for real-world visual reasoning and compositional
  question answering.
\newblock In \emph{Proceedings of the IEEE/CVF conference on computer vision
  and pattern recognition}, 6700--6709.

\bibitem[{Kahneman(2011)}]{human_think_fast_slow1}
Kahneman, D. 2011.
\newblock Thinking, fast and slow.
\newblock \emph{Farrar, Straus and Giroux}.

\bibitem[{Lauren{\c{c}}on et~al.(2023)Lauren{\c{c}}on, Saulnier, Tronchon,
  Bekman, Singh, Lozhkov, Wang, Karamcheti, Rush, Kiela et~al.}]{IDEFICS}
Lauren{\c{c}}on, H.; Saulnier, L.; Tronchon, L.; Bekman, S.; Singh, A.;
  Lozhkov, A.; Wang, T.; Karamcheti, S.; Rush, A.; Kiela, D.; et~al. 2023.
\newblock Obelics: An open web-scale filtered dataset of interleaved image-text
  documents.
\newblock \emph{Advances in Neural Information Processing Systems}, 36:
  71683--71702.

\bibitem[{Lauren{\c{c}}on et~al.(2024)Lauren{\c{c}}on, Tronchon, Cord, and
  Sanh}]{multimodal_survey2}
Lauren{\c{c}}on, H.; Tronchon, L.; Cord, M.; and Sanh, V. 2024.
\newblock What matters when building vision-language models?
\newblock \emph{Advances in Neural Information Processing Systems}, 37:
  87874--87907.

\bibitem[{Li et~al.(2025)Li, Zhang, Chen, Wang, Pu, Cahyono, Yang, Li, and
  Liu}]{M_ICL_survey3}
Li, B.; Zhang, Y.; Chen, L.; Wang, J.; Pu, F.; Cahyono, J.~A.; Yang, J.; Li,
  C.; and Liu, Z. 2025.
\newblock Otter: A multi-modal model with in-context instruction tuning.
\newblock \emph{IEEE Transactions on Pattern Analysis and Machine
  Intelligence}.

\bibitem[{Li et~al.(2024{\natexlab{a}})Li, Zhang, Zhang, Zhang, Li, Li, Ma, and
  Li}]{li2024llava}
Li, F.; Zhang, R.; Zhang, H.; Zhang, Y.; Li, B.; Li, W.; Ma, Z.; and Li, C.
  2024{\natexlab{a}}.
\newblock LLaVA-NeXT-Interleave: Tackling Multi-Image, Video, and 3D in Large
  Multimodal Models.
\newblock \emph{arXiv preprint arXiv:2407.07895}.

\bibitem[{Li et~al.(2019)Li, Yatskar, Yin, Hsieh, and Chang}]{M_ICL_survey4}
Li, L.~H.; Yatskar, M.; Yin, D.; Hsieh, C.-J.; and Chang, K.-W. 2019.
\newblock Visualbert: A simple and performant baseline for vision and language.
\newblock \emph{arXiv preprint arXiv:1908.03557}.

\bibitem[{Li et~al.(2024{\natexlab{b}})Li, Huang, Yang, Venkitesh, Locatelli,
  Ye, Cai, Lewis, and Chen}]{kvcache3}
Li, Y.; Huang, Y.; Yang, B.; Venkitesh, B.; Locatelli, A.; Ye, H.; Cai, T.;
  Lewis, P.; and Chen, D. 2024{\natexlab{b}}.
\newblock Snapkv: Llm knows what you are looking for before generation.
\newblock \emph{Advances in Neural Information Processing Systems}, 37:
  22947--22970.

\bibitem[{Li et~al.(2026)Li, Yang, Shen, Han, Xu, and Tang}]{catp}
Li, Y.; Yang, J.; Shen, Z.; Han, L.; Xu, H.; and Tang, R. 2026.
\newblock Catp: Contextually adaptive token pruning for efficient and enhanced
  multimodal in-context learning.
\newblock In \emph{Proceedings of the AAAI Conference on Artificial
  Intelligence}, volume~40, 6619--6627.

\bibitem[{Liang et~al.(2024)Liang, Xu, Hong, Shang, Wang, Fu, and
  Liu}]{multimodal_survey1}
Liang, Z.; Xu, Y.; Hong, Y.; Shang, P.; Wang, Q.; Fu, Q.; and Liu, K. 2024.
\newblock A survey of multimodel large language models.
\newblock In \emph{Proceedings of the 3rd international conference on computer,
  artificial intelligence and control engineering}, 405--409.

\bibitem[{Lin et~al.(2025)Lin, Lin, Lin, and Ji}]{vtw}
Lin, Z.; Lin, M.; Lin, L.; and Ji, R. 2025.
\newblock Boosting multimodal large language models with visual tokens
  withdrawal for rapid inference.
\newblock In \emph{Proceedings of the AAAI Conference on Artificial
  Intelligence}, volume~39, 5334--5342.

\bibitem[{Luo et~al.(2023)Luo, Xu, Dai, Pasupat, Kazemi, Baral, Imbrasaite, and
  Zhao}]{semantic_similarity}
Luo, M.; Xu, X.; Dai, Z.; Pasupat, P.; Kazemi, M.; Baral, C.; Imbrasaite, V.;
  and Zhao, V.~Y. 2023.
\newblock Dr. icl: Demonstration-retrieved in-context learning.
\newblock \emph{arXiv preprint arXiv:2305.14128}.

\bibitem[{Malinin and Gales(2020)}]{Length-norm_Entropy}
Malinin, A.; and Gales, M. 2020.
\newblock Uncertainty estimation in autoregressive structured prediction.
\newblock \emph{arXiv preprint arXiv:2002.07650}.

\bibitem[{Marino et~al.(2019)Marino, Rastegari, Farhadi, and Mottaghi}]{okvqa}
Marino, K.; Rastegari, M.; Farhadi, A.; and Mottaghi, R. 2019.
\newblock Ok-vqa: A visual question answering benchmark requiring external
  knowledge.
\newblock In \emph{Proceedings of the IEEE/cvf conference on computer vision
  and pattern recognition}, 3195--3204.

\bibitem[{Molchanov et~al.(2016)Molchanov, Tyree, Karras, Aila, and
  Kautz}]{L2_norm}
Molchanov, P.; Tyree, S.; Karras, T.; Aila, T.; and Kautz, J. 2016.
\newblock Pruning convolutional neural networks for resource efficient
  inference.
\newblock \emph{arXiv preprint arXiv:1611.06440}.

\bibitem[{Neo et~al.(2024)Neo, Ong, Torr, Geva, Krueger, and
  Barez}]{visual_process_1}
Neo, C.; Ong, L.; Torr, P.; Geva, M.; Krueger, D.; and Barez, F. 2024.
\newblock Towards interpreting visual information processing in vision-language
  models.
\newblock \emph{arXiv preprint arXiv:2410.07149}.

\bibitem[{Shang et~al.(2025)Shang, Cai, Xu, Lee, and
  Yan}]{attention_based_prune1}
Shang, Y.; Cai, M.; Xu, B.; Lee, Y.~J.; and Yan, Y. 2025.
\newblock Llava-prumerge: Adaptive token reduction for efficient large
  multimodal models.
\newblock In \emph{Proceedings of the IEEE/CVF International Conference on
  Computer Vision}, 22857--22867.

\bibitem[{Singh et~al.(2019)Singh, Natarajan, Shah, Jiang, Chen, Batra, Parikh,
  and Rohrbach}]{textvqa}
Singh, A.; Natarajan, V.; Shah, M.; Jiang, Y.; Chen, X.; Batra, D.; Parikh, D.;
  and Rohrbach, M. 2019.
\newblock Towards vqa models that can read.
\newblock In \emph{Proceedings of the IEEE/CVF conference on computer vision
  and pattern recognition}, 8317--8326.

\bibitem[{Team et~al.(2023)Team, Anil, Borgeaud, Alayrac, Yu, Soricut,
  Schalkwyk, Dai, Hauth, Millican et~al.}]{M_ICL_survey5}
Team, G.; Anil, R.; Borgeaud, S.; Alayrac, J.-B.; Yu, J.; Soricut, R.;
  Schalkwyk, J.; Dai, A.~M.; Hauth, A.; Millican, K.; et~al. 2023.
\newblock Gemini: a family of highly capable multimodal models.
\newblock \emph{arXiv preprint arXiv:2312.11805}.

\bibitem[{Tsimpoukelli et~al.(2021)Tsimpoukelli, Menick, Cabi, Eslami, Vinyals,
  and Hill}]{M_ICL_survey6}
Tsimpoukelli, M.; Menick, J.~L.; Cabi, S.; Eslami, S.; Vinyals, O.; and Hill,
  F. 2021.
\newblock Multimodal few-shot learning with frozen language models.
\newblock \emph{Advances in Neural Information Processing Systems}, 34:
  200--212.

\bibitem[{Vaswani et~al.(2017)Vaswani, Shazeer, Parmar, Uszkoreit, Jones,
  Gomez, Kaiser, and Polosukhin}]{vaswani2017attention}
Vaswani, A.; Shazeer, N.; Parmar, N.; Uszkoreit, J.; Jones, L.; Gomez, A.~N.;
  Kaiser, {\L}.; and Polosukhin, I. 2017.
\newblock Attention is all you need.
\newblock \emph{Advances in neural information processing systems}, 30.

\bibitem[{Ye et~al.(2023)Ye, Wu, Feng, Yu, and
  Kong}]{diversity-oriented-selectionl}
Ye, J.; Wu, Z.; Feng, J.; Yu, T.; and Kong, L. 2023.
\newblock Compositional exemplars for in-context learning.
\newblock In \emph{International Conference on Machine Learning}, 39818--39833.
  PMLR.

\bibitem[{Ye et~al.(2025)Ye, Wu, Lin, and Zhou}]{fit_prune}
Ye, W.; Wu, Q.; Lin, W.; and Zhou, Y. 2025.
\newblock Fit and prune: Fast and training-free visual token pruning for
  multi-modal large language models.
\newblock In \emph{Proceedings of the AAAI Conference on Artificial
  Intelligence}, volume~39, 22128--22136.

\bibitem[{Zhang et~al.(2025{\natexlab{a}})Zhang, Quan, Shen, Yuan, Yan, Xie,
  Wang, Gu, Tang, and Ye}]{layer_redundancy}
Zhang, X.; Quan, Y.; Shen, C.; Yuan, X.; Yan, S.; Xie, L.; Wang, W.; Gu, C.;
  Tang, H.; and Ye, J. 2025{\natexlab{a}}.
\newblock From redundancy to relevance: Information flow in lvlms across
  reasoning tasks.
\newblock In \emph{Proceedings of the 2025 Conference of the Nations of the
  Americas Chapter of the Association for Computational Linguistics: Human
  Language Technologies (Volume 1: Long Papers)}, 2289--2299.

\bibitem[{Zhang et~al.(2024)Zhang, Fan, Ma, Zheng, Huang, Cheng, Gudovskiy,
  Okuno, Nakata, Keutzer et~al.}]{sparsevlm}
Zhang, Y.; Fan, C.-K.; Ma, J.; Zheng, W.; Huang, T.; Cheng, K.; Gudovskiy, D.;
  Okuno, T.; Nakata, Y.; Keutzer, K.; et~al. 2024.
\newblock Sparsevlm: Visual token sparsification for efficient vision-language
  model inference.
\newblock \emph{arXiv preprint arXiv:2410.04417}.

\bibitem[{Zhang et~al.(2025{\natexlab{b}})Zhang, Zhang, Tian, Fu, Zhang, Wu,
  Li, Wang, Wen, Zhang et~al.}]{mme_realworld}
Zhang, Y.; Zhang, H.; Tian, H.; Fu, C.; Zhang, S.; Wu, J.; Li, F.; Wang, K.;
  Wen, Q.; Zhang, Z.; et~al. 2025{\natexlab{b}}.
\newblock Mme-realworld: Could your multimodal llm challenge high-resolution
  real-world scenarios that are difficult for humans?
\newblock In \emph{International Conference on Learning Representations},
  volume 2025, 89655--89701.

\bibitem[{Zhang et~al.(2023)Zhang, Sheng, Zhou, Chen, Zheng, Cai, Song, Tian,
  R{\'e}, Barrett et~al.}]{kvcache2}
Zhang, Z.; Sheng, Y.; Zhou, T.; Chen, T.; Zheng, L.; Cai, R.; Song, Z.; Tian,
  Y.; R{\'e}, C.; Barrett, C.; et~al. 2023.
\newblock H2o: Heavy-hitter oracle for efficient generative inference of large
  language models.
\newblock \emph{Advances in Neural Information Processing Systems}, 36:
  34661--34710.

\bibitem[{Zhao et~al.(2025)Zhao, Wang, Juefei-Xu, Xia, Liu, Wang, Liang, Zhang,
  Metaxas, and Yu}]{visual_pruning_studies1}
Zhao, S.; Wang, Z.; Juefei-Xu, F.; Xia, X.; Liu, M.; Wang, X.; Liang, M.;
  Zhang, N.; Metaxas, D.~N.; and Yu, L. 2025.
\newblock Accelerating multimodal large language models by searching optimal
  vision token reduction.
\newblock In \emph{Proceedings of the Computer Vision and Pattern Recognition
  Conference}, 29869--29879.

\bibitem[{Zou et~al.(2025)Zou, Wang, Yan, Lyu, Zheng, Huang, Chen, Jiang, Liu,
  Tang et~al.}]{zou2025look}
Zou, X.; Wang, Y.; Yan, Y.; Lyu, Y.; Zheng, K.; Huang, S.; Chen, J.; Jiang, P.;
  Liu, J.; Tang, C.; et~al. 2025.
\newblock Look Twice Before You Answer: Memory-Space Visual Retracing for
  Hallucination Mitigation in Multimodal Large Language Models.
\newblock In \emph{International Conference on Machine Learning}, 80873--80899.
  PMLR.

\end{thebibliography}

\begin{thebibliography}{2}
\providecommand{\natexlab}[1]{#1}

\bibitem[{Ye et~al.(2024)Ye, Gan, Ge, Zhang, and Tang}]{ye2024atpllava}
Ye, X.; Gan, Y.; Ge, Y.; Zhang, X.-P.; and Tang, Y. 2024.
\newblock ATP-LLaVA: Adaptive Token Pruning for Large Vision Language Models.
\newblock \emph{arXiv preprint arXiv:2412.00447}.

\bibitem[{Zeng et~al.(2025)Zeng, Li, Wang, Jiang, Wu, Cheng, and
  Hou}]{zeng2025glimpseprune}
Zeng, Q.-S.; Li, Y.; Wang, Q.; Jiang, P.-T.; Wu, Z.; Cheng, M.-M.; and Hou, Q.
  2025.
\newblock A Glimpse to Compress: Dynamic Visual Token Pruning for Large
  Vision-Language Models.
\newblock \emph{arXiv preprint arXiv:2508.01548}.

\end{thebibliography}
\end{document}